%% file: arxiv.tex
\pdfoutput=1

\documentclass[10pt,twocolumn,letterpaper]{article}

\usepackage[letterpaper,textwidth=6.875in,textheight=8.875in,columnsep=0.3125in,
            top=1in,centering]{geometry}

\usepackage{times}
\usepackage{xspace}
\usepackage[dvipsnames]{xcolor}
\usepackage{graphicx}
\usepackage{amsmath}
\usepackage{amssymb}
\usepackage{booktabs}
\usepackage[numbers,sort&compress]{natbib}
\usepackage[hyphens]{url}
\usepackage[format=plain,labelformat=simple,labelsep=period,font=small,compatibility=false]{caption}
\usepackage[font=footnotesize,skip=3pt,subrefformat=parens]{subcaption}
\usepackage{float}%
\usepackage{placeins}%

\makeatletter
\renewcommand\section{\@startsection{section}{1}{\z@}%
  {-10pt plus -2pt minus -2pt}{7pt}{\normalfont\large\bfseries}}
\renewcommand\subsection{\@startsection{subsection}{2}{\z@}%
  {-8pt plus -2pt minus -2pt}{5pt}{\normalfont\fontsize{11}{13}\selectfont\bfseries}}
\renewcommand\subsubsection{\@startsection{subsubsection}{3}{\z@}%
  {-6pt plus -2pt minus -2pt}{3pt}{\normalfont\normalsize\bfseries}}
\renewcommand\paragraph{\@startsection{paragraph}{4}{\z@}%
  {3.25ex \@plus 2pt \@minus .2ex}{-1em}{\normalfont\normalsize\bfseries}}
\def\@listI{\leftmargin\leftmargini
  \parsep 4\p@ \@plus1\p@ \@minus\p@
  \topsep 8\p@ \@plus1\p@ \@minus4\p@
  \itemsep4\p@ \@plus1\p@ \@minus\p@}
\let\@listi\@listI
\makeatother
\input{preamble}

\definecolor{cvprblue}{rgb}{0.21,0.49,0.74}
\usepackage[breaklinks,colorlinks,allcolors=cvprblue]{hyperref}
\usepackage[capitalize]{cleveref}

\title{ImPress: Imitation Learning from VR Human Demonstrations via Contact Pressure-Guided Retargeting}

\author{%
Yuemin Mao$^{*1}$ \quad
Richard Xu$^{*1,2}$ \quad
Uksang Yoo$^{*3}$\\
Romina Mir$^{1,4}$ \quad
Kalie Ching$^{1,4}$ \quad
Jonathan Francis$^{1,4}$ \quad
Jeffrey Ichnowski$^{1,4}$\\[4pt]
{\small $^{1}$Carnegie Mellon University \quad $^{2}$University of Illinois Urbana-Champaign}\\
{\small $^{3}$University of California, Berkeley \quad $^{4}$Bosch Center for Artificial Intelligence}\\[2pt]
{\small $^{*}$Equal contribution}
}
\date{}

\makeatletter
\renewcommand\@maketitle{%
  \newpage\null\vskip -0.5em%
  \begin{center}%
    {\LARGE \@title \par}%
    \vskip 1.2em%
    {\large \lineskip .5em \begin{tabular}[t]{c}\@author\end{tabular}\par}%
  \end{center}%
  \par\vskip 0.5em}
\makeatother

\newcommand{\method}{ImPress}

\newcommand{\abstractextra}{Project videos are at \href{https://vr-impress.github.io/}{\mbox{vr-impress.github.io}}.}

\makeatletter
\providecommand\@LN@col[1]{}
\providecommand\@LN[2]{}
\makeatother

\begin{document}
\maketitle
\input{floats/fig_teaser}
\input{sec/0_abstract}
\input{sec/1_intro}

\input{sec/2_related_work}
\input{sec/3_method}
\input{sec/4_evaluation}
{
    \small
    \bibliographystyle{ieeenat_fullname}
    \bibliography{references}
}

\clearpage
\onecolumn
\appendix
\input{appendix_arxiv}

\end{document}

%% file: preamble.tex
\usepackage{cuted}%

\usepackage{currfile}%

\usepackage{caption}%

\usepackage{multirow}
\usepackage{booktabs}

\usepackage{xcolor}
\usepackage{pifont}
\newcommand{\cmark}{\textcolor{green!50!black}{\ding{51}}}
\newcommand{\xmark}{\textcolor{red!70!black}{\ding{55}}}

%% file: floats/fig_teaser.tex
\begin{strip}
\centering
\includegraphics[width=0.8\textwidth]{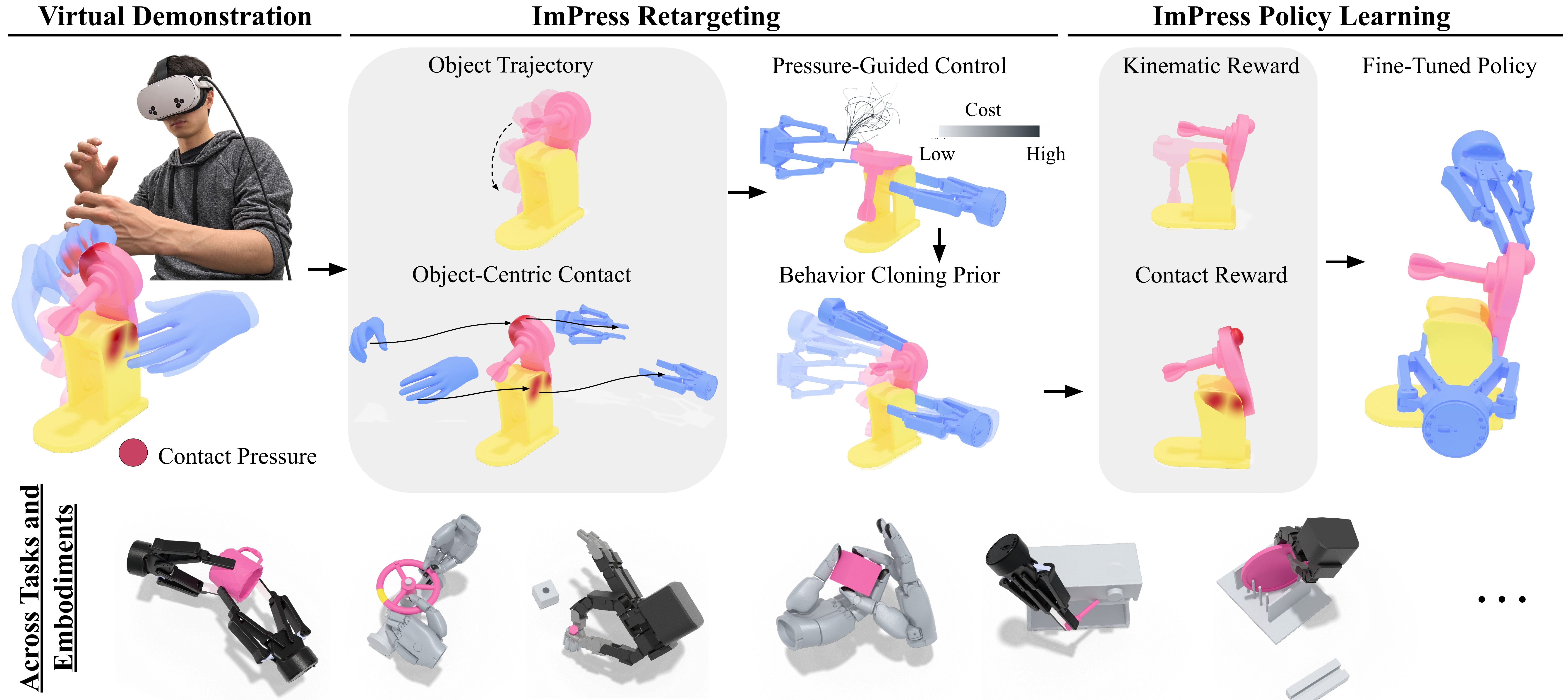}
\captionsetup{hypcap=false}
\vspace{-4pt}
\captionof{figure}{\footnotesize 
\textbf{\method{} overview.} \textbf{Virtual demonstration:} an operator manipulates simulated objects in immersive virtual reality (VR), and the simulator records hand and object motion with dense contact pressure. \textbf{\method{} retargeting:} robot grasps are initialized on the object regions the human loaded, and MPPI samples contact adjustments biased toward these regions, scoring each rollout against the demonstrated object motion and contact. \textbf{\method{} policy learning:} a behavior cloning prior trained on successful retargeted executions is fine-tuned with a contact reward on the object regions the robot loaded in those executions. \textbf{Bottom:} the same pipeline and settings apply across tasks and robot embodiments.}
\captionsetup{hypcap=true}
\label{fig:front}%

\end{strip}

%% file: sec/0_abstract.tex
\begin{abstract}
Dexterous manipulation depends on how the hand interacts with an object and how the object interacts with its surroundings. Contact pressure provides a representation of these interactions and can guide their transfer from humans to robots.
We present \method{}, a framework built around contact pressure for learning dexterous robot manipulation from immersive virtual reality (VR) human demonstrations.
First, the \method{} demonstration collection pipeline lets operators demonstrate manipulation tasks directly inside a physics simulator, recording dense contact pressure fields without instrumenting the hands or objects. The resulting \method{} dataset contains 7{,}100 demonstrations of 71 contact-rich manipulation tasks. Each demonstration records hand-object and, where present, object-object contact pressure, and can be replayed directly in simulation. Second, the \method{} retargeting pipeline uses the recorded pressure to guide where each robot makes contact during model predictive path integral (MPPI) control, without requiring correspondence between human and robot hand parts. Across eight tasks and three robot end effectors, it achieves a success rate of 72.4\% compared with 32.0\% for the strongest baseline and leads on every task-embodiment pair.
Third, the \method{} policy learning pipeline trains diffusion policies on the retargeted trajectories and fine-tunes them with reinforcement learning, using a reward that preserves the robot's contacts from its own successful executions. On unseen object configurations, contact-guided reinforcement learning improves average success from 32.9\% with behavior cloning to 55.7\%, versus 52.1\% for motion-guided RL, with higher average success on all tasks.
\ifdefined\abstractextra\abstractextra\fi
\end{abstract}

%% file: sec/1_intro.tex
\section{Introduction}
\label{sec:intro}

Dexterous manipulation, whether reorienting an object, passing it between hands, or assembling parts, requires coordinating motion with changes in contact, which makes successful behaviors hard to discover by trial and error. Human demonstrations are a natural source of supervision because people can readily perform manipulation strategies that robots struggle to acquire \cite{atkeson1997robot, billard2008robot,argall2009survey}.
Collecting such demonstrations has become increasingly practical through portable wearable systems~\cite{wang2024dexcap,xu2025dexumi}, motion capture~\cite{taheri2020grab,fan2023arctic,zhan2024oakink2}, multiview video~\cite{chao2021dexycb}, and large-scale egocentric recordings~\cite{fu2025gigahands,hoque2026egodex}.
These sources provide rich observations of how people move their hands and the objects they manipulate.

The remaining challenge is transferring these demonstrations across embodiments. Human and robot hands differ in kinematics, geometry, actuation, and feasible contact configurations.
Conventional retargeting nonetheless maps geometric features of the human hand, such as joint configurations or fingertip positions, to the robot~\cite{antotsiou2018task,orbik2021retargeting}.
This transfers motion but not necessarily manipulation, because objects respond not to hand poses but to the physical interactions those poses produce.
Different hands can achieve the same effect through different configurations and contact locations, while similar hand trajectories can produce different outcomes when contacts or forces differ. This gap widens as the robot's morphology diverges from the human hand. Transferring manipulation therefore means transferring the \emph{interaction}, not the hand pose.

Recent work therefore moves beyond direct pose matching. Joint modeling of human, robot, and object motion~\cite{park2025learning}, functional retargeting~\cite{mandi2025dexmachina}, and physics-based optimization~\cite{liu2024quasisim} aim to reproduce the object's motion rather than the human's.
Yet object motion does not fully describe the interaction that produced it. Methods that also transfer human contact regions or hand-object contact structure~\cite{lakshmipathy2025kinematic,wu2026toporetarget,ren2026c2dex} capture where the interaction occurs, but not how load is transmitted through those contacts.
A few recent methods go further and use force directly. SoftAct~\cite{yoo2026softact} retargets VR demonstrations with contact forces to a soft hand, ReForce~\cite{wu2026reforce} conditions corrections to kinematic retargeting on force, and CHORD~\cite{zhu2026learning} guides policy learning with contact wrenches from human demonstrations. These works suggest that force is a key signal for transferring contact-rich manipulation across embodiments.

Measuring these forces during human demonstrations, however, is difficult. Motion capture and video record how hands and objects move but not the forces between them. Tactile gloves and pressure sensors add force measurements, but they cover only the instrumented surfaces, rarely capture contact between objects, and must be synchronized with separately captured motion. \method{} instead lets operators demonstrate directly inside a physics simulator through immersive virtual reality (VR), without instrumenting the hands or objects. Because hand motion, object motion, and contact pressure come from one simulation, each demonstration is self-consistent and replays faithfully. Unlike prior VR systems \cite{yoo2026softact, kumar2015haptix}, \method{} records the full pressure distribution over every hand-object and object-object contact patch, which tells us not only where the hand pressed but also which object surfaces must stay free.

\method{} uses this recorded pressure as a prior over where a robot should make contact, rather than as a target to match. During physics-based retargeting, robot contacts are proposed more often on object regions the human loaded more heavily, but the search can move away from them when the robot hand's geometry requires. \method{} then trains diffusion policies on the successful retargeted executions and fine-tunes them with reinforcement learning, rewarding the policy for loading the same object regions the robot loaded in those executions rather than for following their motion (Fig.~\ref{fig:front}).

Across eight representative tasks and three robot embodiments, \method{} retargeting succeeds on 72.4\% of demonstrations, more than twice the success rate of the strongest baseline, SPIDER~\cite{pan2025spider} with contact guidance (32.0\%). The largest gains come from handovers and insertions, which depend most on where and when contact is made. For policy learning on unseen object configurations and perturbed physics, fine-tuning with the contact reward raises average success from 32.9\% for behavior cloning to 55.7\%. It also achieves higher average success than a motion-tracking reward on every evaluated task.

In summary, this paper makes three contributions:
\begin{itemize}
    \item \textit{VR pipeline and dataset:} 7{,}100 simulation-replayable demonstrations of 71 tasks with dense hand-object and object-object contact pressure, recorded without instrumenting hands or objects.
    \item \textit{Contact pressure-guided retargeting}, which transfers demonstrations across robot end effectors without part correspondence or embodiment-specific settings.
    \item \textit{Contact-guided policy learning}, which fine-tunes diffusion policies with a reward built from the robot's contacts in its own successful executions.
\end{itemize}

%% file: sec/2_related_work.tex
\section{Related Work}
\label{sec:related_work}

\subsection{Human Demonstration Collection}

Prior work has collected human demonstrations with wearable devices~\cite{wang2024dexcap,xu2025dexumi}, motion capture and multiview video~\cite{taheri2020grab,chao2021dexycb,fan2023arctic,zhan2024oakink2}, and large-scale multiview or egocentric recordings~\cite{fu2025gigahands,hoque2026egodex}.
These sources capture hand and object motion, from which contact can only be inferred through the proximity of fitted meshes.
Measuring contact directly requires additional sensing, such as thermal imprints~\cite{brahmbhatt2019contactdb,brahmbhatt2020contactpose}, tactile gloves~\cite{sundaram2019stag,song2025opentouch,ni2026tactidex}, or pressure-sensing pads~\cite{grady2022pressurevision,zhao2025egopressure}.
Each sensor observes only part of the interaction, and contact between objects is rarely recorded.

Real-world demonstrations do not guarantee faithful replay in simulation, where transfer to robots usually takes place. Recent work therefore reconstructs physically executable interactions, either by re-enacting them with a learned policy~\cite{xu2025dexcanvas} or by optimizing them with physics in the loop~\cite{choi2026graspandlift}.
Collecting demonstrations inside the simulator avoids this reconstruction.
MuJoCo HAPTIX~\cite{kumar2015haptix} lets users control a simulated hand with a data glove, and its demonstrations have bootstrapped dexterous reinforcement learning~\cite{rajeswaran2017learning}.
More recently, SoftAct~\cite{yoo2026softact} records VR demonstrations of a simulated human hand along with the contact forces it applies, and retargets them to a robot afterwards. \method{} takes a similar approach, using a hydroelastic contact model to record the pressure distribution over every hand-object and object-object contact patch.

\subsection{Cross-Embodiment Retargeting}
\label{sec:rw_retargeting}

Retargeting methods transfer human demonstrations to robots by matching hand kinematics, reproducing object motion, or transferring the human contacts. Kinematic methods match joint angles, fingertip positions, or keypoint vectors across embodiments~\cite{antotsiou2018task,orbik2021retargeting,handa2020dexpilot,qin2022dexmv,qin2023anyteleop,yin2025geometric}, but do not ensure that the object moves as demonstrated.
Physics-based methods track the demonstrated object trajectory in simulation, using reinforcement learning~\cite{dasari2023pgdm,chen2024objdex,lum2025crossing,liu2025dextrack,li2025maniptrans,mandi2025dexmachina} or trajectory optimization~\cite{liu2024quasisim,pan2025spider,dong2026}.
Some also use human contact as guidance through contact rewards~\cite{li2025maniptrans,mandi2025dexmachina} or a curriculum of virtual constraints on demonstrated hand-object contact pairs~\cite{pan2025spider}. Their search still runs over robot joints or actions, so the optimizer decides where the robot holds the object. Contact-based methods transfer the human contacts directly by mapping contact regions onto the robot hand~\cite{lakshmipathy2025kinematic,yang2026contactanchored}, preserving hand-object interaction graphs~\cite{wu2026toporetarget,ren2026c2dex}, or tracking demonstrated contact forces~\cite{yoo2026softact,wu2026reforce,dai2026card}.
These methods require a correspondence between human and robot hand parts, defined for each embodiment.

\method{} instead turns the pressure the human applied to the object surface into a sampling distribution over robot contact positions in receding-horizon MPPI~\cite{williams2017mppi}.
It needs no part correspondence and no force targets, and the robot's contacts can depart from the human's where needed.

\subsection{Policy Learning from Demonstrations}
\label{sec:rw_learning}

Robot policies can be learned from retargeted demonstrations through imitation learning, reinforcement learning, or a combination of the two.
Imitation learning trains dexterous policies on robot data derived from human demonstrations~\cite{qin2022dexmv,wang2024dexcap,xu2025dexumi}, often with diffusion policies~\cite{chi2023diffusion} and with demonstrations augmented to new object configurations~\cite{mandlekar2023mimicgen,jiang2025dexmimicgen}.
Because such policies recover poorly from deviations, recent work refines them with reinforcement learning, through residual policies~\cite{ankile2024resip,yuan2024policydecorator} or by optimizing the diffusion process directly~\cite{ren2025dppo,wagenmaker2025dsrl}.
The reward in this stage usually tracks the demonstrated trajectory~\cite{feng2026regrind}, as in the physics-based retargeting methods above, sometimes with terms on human contacts~\cite{hsieh2025dexman} or contact wrenches~\cite{zhu2026learning}.
Such rewards tie the policy to one motion or require mapping human contacts to the robot.

\method{} instead rewards contact on the object regions that the robot itself loaded in successful retargeted executions, so the policy can change its motion while preserving the interaction that made the task succeed.

%% file: sec/3_method.tex
\section{Method}

\subsection{Problem Formulation}
We consider transferring contact-rich human manipulation demonstrations to robot end effectors with diverse kinematics and contact geometries. Rather than reproducing the human hand configuration or the exact contact locations, the goal is to preserve the task-relevant physical interactions and the resulting object motion.

A human demonstration of length $T$ is represented as
\[
\mathcal{D}
    = \{(\mathbf{h}_t, \mathbf{s}_t,
         \mathcal{C}^{\mathrm{HO}}_t,
         \mathcal{C}^{\mathrm{OO}}_t)\}_{t=1}^{T},
\]
where $\mathbf{h}_t$ is the human hand state and $\mathbf{s}_t$ contains the states of all task-relevant objects. $\mathcal{C}^{\mathrm{HO}}_t$ denotes the contact patches between the human hand and the objects, and $\mathcal{C}^{\mathrm{OO}}_t$ denotes the contact patches among objects. Together, these observations capture both how the hand interacts with an object and the interactions that object establishes with others.

Given a demonstration $\mathcal{D}$ and a target robot embodiment $\mathcal{E}$, we seek a robot command sequence
$\mathcal{U}^{\mathcal{E}} = \{\mathbf{u}^{\mathcal{E}}_t\}_{t=1}^{T'}$
that accomplishes the demonstrated task when executed in simulation. The command sequence may differ in timing from the demonstration, and each embodiment may use its own hand configurations and contacts. The same retargeting pipeline, with the same settings, should apply across embodiments, using the recorded contact patches and object motion to guide the search for feasible robot behavior.

\subsection{VR-Based Human Demonstration Collection}
\label{sec:vr-demo}
\method{} collects demonstrations in immersive virtual reality (VR) inside a physics simulator, so that hand motion, object motion, and contact are recorded together and replay consistently in simulation.

\vspace{-10pt}
\paragraph{Demonstration collection setup.}
\input{floats/fig_data_collection}

Operators interact with objects through simulated hands in a virtual environment. A Meta Quest headset tracks the operator's hands and displays a first-person view of the Isaac Lab environment~\cite{mittal2025isaac}, streamed through CloudXR (Fig.~\ref{fig:data_collection}a,b). Each \emph{tracked hand} from the headset's native OpenXR hand tracking is mapped onto a calibrated \emph{target hand} with MANO kinematics~\cite{MANO2017}, and an articulated \emph{simulated hand} follows this target through force- and torque-limited PD control. Separating the \emph{target} and \emph{simulated} hands is what makes grasping possible without haptic feedback. When the simulated fingers touch an object, contact stops them at its surface, while the target fingers keep closing with the operator's hand. The controller turns this gap into grip force (Fig.~\ref{fig:data_collection}c).

We use Newton as the simulation backend of Isaac Lab and simulate the hands and objects with hydroelastic contact~\cite{elandt2019pressure}. Instead of discrete contact points, hydroelastic contact computes a patch over the overlapping surfaces and assigns each patch element a pressure $p=k_h d$ proportional to its penetration depth $d$, with a contact stiffness of $k_h=10^{11}\,\mathrm{Pa/m}$ for all hands and objects (Fig.~\ref{fig:data_collection}d).

\vspace{-10pt}
\paragraph{Recorded data.}
Each episode stores its task configuration, including collision geometry, physics parameters, initial object states, and success criterion, so that the task can be restored in the original simulation. At every simulation step, the pipeline records the target and simulated hand states, object poses, articulated joint states, and all hand-object and object-object contact patches. Hand states consist of wrist poses and joint rotations convertible to MANO pose parameters, and each contact patch stores its surface geometry, the pressure on each element, and the identities of the contacting shapes. \method{} treats the recorded pressure distribution as a spatial cue for relative contact loading rather than as a calibrated force target.

\subsection{Retargeting with Contact Pressure Guidance}
\label{sec:retargeting}

Given a VR demonstration, \method{} generates robot commands in the same physics simulation used for data collection. Retargeting has two stages: contact-guided grasp initialization, followed by receding-horizon model predictive path integral (MPPI) control. Recorded hand-object contact determines where the robot grasps, how MPPI samples, and when the robot should touch or release the object, while recorded object motion and object-object contact define the remaining cost terms. The same procedure and settings apply to every embodiment.

\vspace{-10pt}
\paragraph{Grasp initialization.}
\method{} divides the demonstration into contact windows, each spanning one continuous period of human hand-object contact. For each window, \method{} proposes robot grasps that start from the human's wrist pose and place the robot's contact pads on surface regions the human loaded. It scores the proposals by how well they cover the human's contact load and wrenches and how closely they resemble the human hand pose, and it discards proposals that violate joint limits or collide with surrounding geometry. \method{} then screens the best proposals in whole-task simulated rollouts and uses the best-scoring one to initialize a nominal robot trajectory. If these rollouts show lagging motion or in-hand slip, \method{} locally slows down the reference and screens the proposals again.

\vspace{-10pt}
\paragraph{Contact-space parameterization.}
\method{} searches over contacts rather than joint angles. For a grasp with $P$ contact pads, $2P+2$ variables adjust the target contacts. Two variables shift the whole contact pattern across the object surface. Two variables per pad, except one reference pad, move individual pads along the surface. One variable rolls the pattern about the squeeze axis between the most opposed pads, and one adds finger closure. Contact inverse kinematics maps these targets to a wrist pose and finger configuration. These variables set the approach and initial grasp, and further increments of them at regular intervals adjust the grasp as the object moves. We refer to the initial variables and each increment as a contact variable set. When the human lets go, additional variables shape how the hand opens and retreats.

\vspace{-10pt}
\paragraph{Contact pressure-guided sampling.}
Each contact variable set $g$, belonging to either the initial grasp or a later increment, samples its contact shift from the pressure the human applied over the corresponding demonstration frames. Let $L_{g,r}$ be the load accumulated at object-surface region $r$, and $\boldsymbol{\delta}_r$ the shift that moves the grasp center to $r$. Among nearby regions whose surface normals align with the squeeze axis, \method{} draws the shift $\boldsymbol{\delta}_r$ toward region $r$ with probability
\begin{equation}
q_g^{\mathrm{demo}}(\boldsymbol{\delta}_r) \propto L_{g,r}\exp\!\left(-\frac{\|\boldsymbol{\delta}_r-\boldsymbol{\mu}_g\|^2}{2h_g^2}\right),
\label{eq:pressure}
\end{equation}
where $\boldsymbol{\mu}_g$ is the current shift and $h_g$ sets the locality. \method{} mixes this demonstration proposal with a Gaussian $q_g^{\mathrm{elite}}$ fitted to the best previous samples,
\begin{equation}
q_g = \rho_g\, q_g^{\mathrm{demo}}+(1-\rho_g)\, q_g^{\mathrm{elite}},
\label{eq:mixture}
\end{equation}
where $\rho_g$ decays with the number of MPPI updates. The demonstration therefore guides early samples, and the controller's own experience takes over later. All other variables use Gaussian perturbations. The recorded pressure only shapes where contacts are proposed and is never used as a force target.

\vspace{-10pt}
\paragraph{Rollout objective.}
\method{} simulates each candidate $\mathbf{z}$, a sample of all search variables, over the planning horizon and scores the resulting object behavior. The per-frame cost tracks the object's pose relative to nearby objects and fixtures, with tolerances that tighten near contact. Where object-object contact was recorded, it also compares contact gaps, load distribution, force and moment directions, and insertion depth. Further terms penalize missing robot contact while the human touches the object, premature contact with other objects, pose and articulation errors of the other objects and fixtures, and interpenetration. After a release, the cost penalizes motion of the released object beyond what the demonstration shows, as well as lingering robot contact. The total cost is
\begin{equation}
J_t(\mathbf{z}) = \bar{\ell}_t(\mathbf{z}) + w_{\mathrm{term}}\,\bar{\ell}^{\,\mathrm{term}}_{t}(\mathbf{z}) + R_t(\mathbf{z}),
\label{eq:objective}
\end{equation}
where $\bar{\ell}_t$ is the per-frame cost averaged over the horizon, $\bar{\ell}^{\,\mathrm{term}}_{t}$ emphasizes the relative object pose at the end of the horizon, and $R_t$ collects penalties on grasp quality and excess closure. When two hands act on the same object, their costs are combined so that a candidate scores well only if the hands succeed together.

\vspace{-10pt}
\paragraph{Receding-horizon MPPI.}
Within each replanning step, every MPPI iteration weights candidate $i$ by
\begin{equation}
w_i \propto \exp\!\left(-\frac{J_i-J_{\min}}{\lambda}-\gamma D(\mathbf{z}_i)\right),
\label{eq:mppi}
\end{equation}
where $J_i=J_t(\mathbf{z}_i)$, the temperature $\lambda$ scales with the spread of the sampled costs, and $D$, weighted by $\gamma$, penalizes deviation from the nominal plan. The nominal plan is then updated to the weighted average of the candidates. The controller plans $3\,\mathrm{s}$ ahead, executes the first $0.25\,\mathrm{s}$ of the updated plan, and replans from the resulting simulator state. Horizons that do not reach any contact window follow the nominal plan without optimization.
The executed trajectory is the output of \method{}. The task success criterion is never used during retargeting: MPPI optimizes only the costs above, and the criterion is applied once to the final executed trajectory for evaluation.

\subsection{Policy Learning from Retargeted Demonstrations}
\label{sec:policy-method}

The \method{} retargeting pipeline produces physically feasible robot trajectories that accomplish the demonstrated tasks across different robot end effectors. Although these trajectories provide supervision for imitation learning, policies trained solely through behavior cloning may struggle to recover from deviations or adapt to unseen object configurations and dynamics. We therefore initialize policies from retargeted trajectories and refine them through contact-guided reinforcement learning.

\vspace{-10pt}
\paragraph{Policy initialization.}
We train a state-based Diffusion Policy~\cite{chi2023diffusion}, denoted by $\pi_\theta$ with parameters $\theta$, on successful retargeted trajectories. Following~\cite{mandlekar2023mimicgen}, we augment the training data by transferring demonstrations to different object configurations and retaining successful simulated executions. The policy observes the current wrist and finger states together with the poses of task-relevant object parts, and predicts a sequence of wrist and finger targets. Only the first portion of each predicted sequence is executed before the policy receives a new observation. The policy does not require contact measurements as inputs.

\vspace{-10pt}
\paragraph{Contact-guided reinforcement learning.}
Tracking demonstrated motions can constrain the policy when object configurations or physical properties change. We instead guide policy refinement using the contact regions and forces established during successful retargeted executions. These provide robot-specific references for where and how strongly to load the object, while allowing the policy to adapt its motion.

For each task-relevant object part $j\in\mathcal{J}$, we aggregate the normal contact forces exerted by the robot during retargeting over $R_j$ surface regions. A binary reference mask $\hat{\mathbf{m}}^j\in\{0,1\}^{R_j}$ selects the regions accounting for 80\% of the accumulated contact load. The corresponding reference force $\hat F^j>0$ is the median force supported by these regions during retargeting.

During policy rollouts, the vector $\mathbf{f}_t^j\in\mathbb{R}_{\geq 0}^{R_j}$ contains the normal contact forces on part $j$ at time $t$, aggregated across robot contacts within each surface region. The force applied to the reference regions is $F_t^j=\hat{\mathbf{m}}^{j\top}\mathbf{f}_t^j$, and its fraction of the total contact force is $\eta_t^j=F_t^j/\max(\|\mathbf{f}_t^j\|_1,\epsilon)$, where $\epsilon>0$ prevents division by zero. The contact reward is
\begin{equation}
r_{\mathrm{con},t} =
\sum_{j\in\mathcal{J}}
\left[
\mathbb{I}[\|\mathbf{f}_t^j\|_1>0](2\eta_t^j-1)
+\beta\min\left(\frac{F_t^j}{\hat F^j},1\right)
\right],
\label{eq:contact-reward}
\end{equation}
where $\mathbb{I}[\cdot]$ is the indicator function and $\beta>0$ weights the force-sufficiency term. The first term encourages the policy to concentrate contact forces on the reference regions and penalizes contact elsewhere when contact occurs. The second encourages sufficient contact force without rewarding arbitrarily large forces. Unlike directly matching human contact forces, this reward uses references from successful executions of the target robot. It therefore accounts for differences in hand morphology and contact mechanics while allowing the policy to adapt its motion.

\vspace{-10pt}
\paragraph{Policy fine-tuning.}
We fine-tune the pretrained Diffusion Policy using Diffusion Policy Policy Optimization (DPPO)~\cite{ren2025dppo}, which applies policy-gradient optimization to the diffusion denoising process. The reward combines the task objective with contact guidance, $r_t=r_{\mathrm{task},t}+w_{\mathrm{con}}r_{\mathrm{con},t}$, where $r_{\mathrm{task},t}$ measures task completion and object articulation progress, and $w_{\mathrm{con}}>0$ controls the contribution of contact guidance. Contact forces are evaluated in simulation during training, while the policy operates from state observations alone.

To isolate the contribution of contact guidance, we compare against motion-guided reinforcement learning, which instead encourages tracking the reference wrist or object trajectory from retargeted executions using
$r_{\mathrm{motion},t}=\exp(-\|\hat{\mathbf{x}}_t-\mathbf{x}_t\|_2/\ell)$.
Here, $\hat{\mathbf{x}}_t$ and $\mathbf{x}_t$ denote the reference and executed motion states, respectively, and $\ell>0$ controls the tracking tolerance. This comparison examines whether preserving contact interactions provides more effective guidance for policy refinement than reproducing demonstrated motion.

%% file: floats/fig_data_collection.tex
\begin{figure*}[t]
  \centering
  \includegraphics[width=0.8\linewidth]{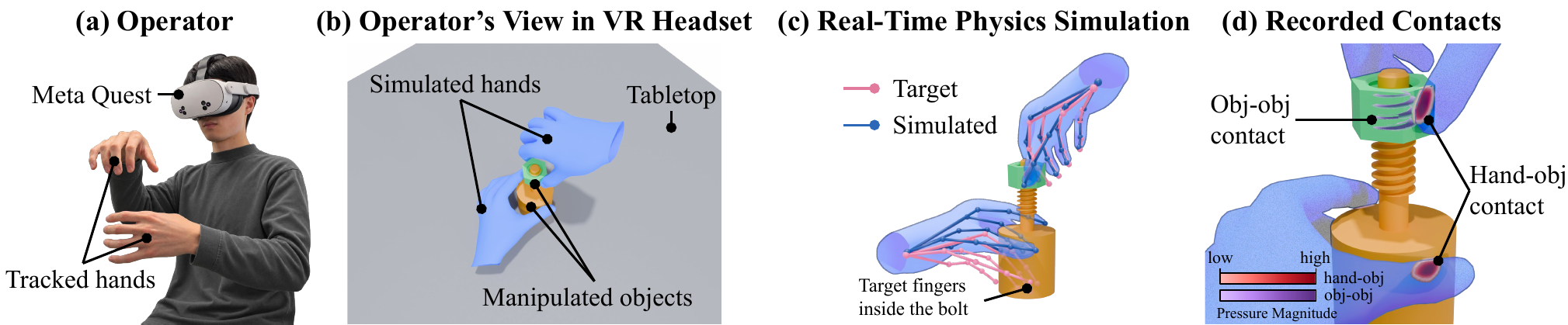}
  \caption{ \footnotesize \textbf{\method{} VR demonstration collection setup.} (a) A Meta Quest headset tracks the operator’s hands. (b) The operator views the simulated hands and objects from a first-person perspective. (c) The tracked hand is mapped onto a target hand, which a physically simulated hand follows. Contact stops the simulated fingers at the object's surface where the target fingers close further, and this extra closure becomes grip force. (d) The pipeline records hand-object and object-object contact patches at each simulation step alongside hand and object motion.}
  \label{fig:data_collection}
  \vspace{-10pt}
\end{figure*}

%% file: sec/4_evaluation.tex
\section{Evaluation}
\label{sec:evaluation}

We evaluate three aspects of \method{}: the content of the \method{} dataset, the success rate of contact pressure-guided retargeting across three robot embodiments, and the performance of policies learned from the retargeted demonstrations. Every task outcome is judged by the success rule stored with the \method{} dataset.

\subsection{\method{} Dataset}
\label{sec:dataset_eval}

\input{floats/tab_dataset_comparison}
\input{floats/fig_dataset_composition}
\input{floats/fig_retargeting_task}
\input{floats/tab_retargeting_result}
The \method{} dataset contains 7{,}100 successful demonstrations of 71 contact-rich manipulation tasks, 100 per task, each starting from a randomized initial scene, and spans 14.6 hours, or 13.1 million frames at 250\,Hz. The tasks fall into seven categories (Fig.~\ref{fig:dataset_composition}a) and involve 123 objects (Fig.~\ref{fig:dataset_composition}c), including custom-built objects, geometric primitives, and assets from FurnitureBench~\cite{heo2023furniturebench}, ARCTIC~\cite{fan2023arctic}, Factory~\cite{narang2022factory}, YCB~\cite{calli2015ycb}, OakInk2~\cite{zhan2024oakink2}, AutoMate~\cite{tang2024automate}, and DexVerse~\cite{yao2026dexverse}. The median demonstration length ranges from 3.8\,s to 13.9\,s across categories (Fig.~\ref{fig:dataset_composition}b). In total, 2{,}756 demonstrations involve contact from both hands, and 4{,}193 include object-object contact. Contact is recorded at every 250\,Hz simulation step. Contact patches are resolved at 0.5\,mm, and the hand mesh has a median triangle area of 0.12\,mm\textsuperscript{2} over the entire hand (Fig.~\ref{fig:dataset_composition}d).

Many hand-object interaction datasets record hand and object motion without releasing contact labels~\cite{chao2021dexycb,kwon2021h2o,fan2023arctic,zhan2024oakink2,liu2024taco,banerjee2025hot3d,fu2025gigahands}, so Table~\ref{tab:dataset_comparison} only lists datasets that provide them. The \method{} dataset records contact pressure for both hand-object and object-object contact, and its demonstrations replay faithfully in simulation, where retargeting and policy learning are typically performed. Together with per-task success criteria and 100 demonstrations per task across diverse tasks and objects, these properties make the \method{} dataset a ready starting point for downstream tasks.

\subsection{\method{} Retargeting}
\label{sec:retarget_eval}

\paragraph{Tasks and embodiments.}
We evaluate \method{} on eight representative tasks (Fig.~\ref{fig:retargeting_tasks}) using all 100 demonstrations per task. 
Three involve articulated objects: \textit{Handle Turning} on a fixed espresso machine, \textit{Mixer Opening} on a floating mixer, and bimanual \textit{Handwheel Rotation}. \textit{Cube Handover} and \textit{Mug Flipping} both involve transferring an object between hands, with the latter also requiring object reorientation. The three insertion tasks, \textit{Dish Racking}, \textit{Precision Peg Insertion}, and \textit{Square Peg Insertion}, increase in difficulty, with a clearance of 0.3\,mm for both peg insertion tasks. We evaluate three floating-wrist embodiments that vary in their morphological similarity to the human hand: the Robotiq 2F-140 parallel-jaw gripper, the larger four-fingered Allegro hand, and the smaller five-fingered Sharpa hand.

\vspace{-10pt}
\paragraph{Protocol.}

Each demonstration is retargeted once per embodiment, with a fixed random seed, and the executed trajectory is the output. Whether a demonstration is retargeted to one or two robot end effectors depends on how many hands make contact in it.
A run succeeds only if its final state satisfies the task rule, and a run that finds no feasible grasp, exceeds its time limit, or crashes counts as a failure. All embodiments and demonstrations share the same settings, with no task- or embodiment-specific tuning (Fig.~\ref{fig:retargeting_one_demo}).

\vspace{-10pt}

\paragraph{Baselines.}
We compare against kinematic retargeting, which maps the recorded hand motion to each robot and replays it open loop, and SPIDER~\cite{pan2025spider}, which refines a kinematic reference through sampling-based optimization. We run SPIDER's released code with its default settings and our robot models, with and without its contact guidance (SPIDER+CG), which pulls the object along its demonstrated trajectory with decaying virtual actuators.

\vspace{-10pt}
\paragraph{Results.}

Across all eight tasks and three embodiments, \method{} succeeds on 72.4\% of runs, compared with 32.0\% for SPIDER+CG, 28.2\% for SPIDER, and 25.0\% for kinematic retargeting (Table~\ref{tab:retarget_main}). It achieves the highest success rate on every task for every embodiment. Most of the gain comes from the five tasks in which the manipulated object contacts another object or is passed between hands: \textit{Cube Handover}, \textit{Mug Flipping}, \textit{Dish Racking}, and the two peg insertions, on which neither SPIDER variant succeeds. These tasks require a grasp that leaves the mating surfaces free and a release timed to the placement or transfer. \method{} reads both from the demonstrated contact. The grasp location comes from where the hand touched the object, the surfaces to keep free come from object-object contact, and the release comes from when hand contact ended. The baselines, in contrast, mostly follow the demonstrated motion. The gap is smaller on the three articulated-object tasks, where a firm grasp is often enough to drive the object.

To isolate the contribution of contact pressure guidance, we remove it from grasp proposals, MPPI sampling, and the missing-contact cost, while retaining the human wrist pose as the grasp seed and the demonstrated contact timing. On all 100 demonstrations of each task, success drops by 1.0, 1.9, and 3.8 percentage points on the Robotiq, Allegro, and Sharpa, respectively, and by 2.2 points overall. Averaged over the three embodiments, success falls by 9.3, 9.0, and 4.3 points on \textit{Dish Racking}, \textit{Cube Handover}, and \textit{Mug Flipping}, respectively, tasks that require grasping specific regions of the object. On the articulated-object tasks, which a firm grasp anywhere can drive, success remains above 90\% without contact guidance. Removing pressure guidance thus lowers success on every embodiment, with the largest effect where the task constrains where the robot must hold the object.

\subsection{\method{} Policy Learning}
\label{sec:policy_eval}
\input{floats/fig_retarget_one_demo}

\input{floats/tab_policy_learning}

\paragraph{Generalization to unseen configurations.}
We evaluate learned policies on unseen initial object configurations. We compare behavior cloning (BC), CHORD~\cite{zhu2026learning}, and reinforcement learning (RL) with motion- or contact-based rewards.

As shown in Table~\ref{tab:policy}, contact-guided RL improves average success from 32.9\% with BC to 55.7\%, while motion-guided RL achieves 52.1\%. Both RL variants improve upon BC across all tasks and hand embodiments, suggesting that fine-tuning enables policies to handle conditions beyond retargeted demonstrations. CHORD, which uses contact-wrench guidance from demonstrations, achieves substantially lower success under these evaluation conditions.

\vspace{-10pt}
\paragraph{Effect of contact guidance.}
Contact-guided RL outperforms motion-guided RL in 10 of the 12 task-embodiment pairs and achieves higher average success on all four tasks. The largest gains occur in \textit{Mixer Opening} and \textit{Dish Racking}, with improvements of 6.2 and 4.6 percentage points averaged across embodiments, respectively. Gains are smaller in \textit{Handle Turning}, where both methods already achieve near-perfect success. Motion guidance performs slightly better for Sharpa on \textit{Handle Turning} and \textit{Mug Flipping}.

These results suggest that preserving task-relevant contact locations and forces provides a more effective learning signal than tracking demonstrated motion. By rewarding the interactions underlying successful manipulation, contact guidance lets the policy adapt its motion to new object configurations and dynamics.

\section{Conclusion}
We present \method{}, an imitation learning framework built around contact pressure. Operators demonstrate tasks in immersive VR inside a physics simulator, which records dense hand-object and object-object pressure alongside motion without instrumenting the hands or objects. \method{} then uses these pressure fields to guide retargeting toward grasps and motions that reproduce the demonstrated effects on objects, outperforming the baselines across all tested tasks and embodiments. The successful retargeted executions in turn supply both training trajectories for diffusion policies and contact references for reinforcement learning. Under unseen object configurations, this fine-tuning substantially improves success over behavior cloning, and the contact reward yields higher average success than motion tracking on every evaluated task.

\vspace{-10pt}
\paragraph{Limitations and future work.}
The current evaluation uses floating end effectors in simulation. A natural next step is to extend retargeting to arm-mounted end effectors by incorporating arm reachability and collision constraints, and then to evaluate how well the retargeted trajectories and learned policies transfer to physical robots. More broadly, the \method{} dataset opens several research directions beyond retargeting. Its replayable demonstrations and dense contact pressure fields can support learning contact-aware manipulation policies directly from human demonstrations, synthesizing physically plausible hand-object interactions, estimating contact from visual observations, and benchmarking cross-embodiment transfer on a broad range of tasks and embodiments.

%% file: floats/tab_dataset_comparison.tex
\begin{table}[t]
\centering
\caption{\footnotesize \textbf{Comparison between hand-object interaction datasets with contact labels.} \textbf{Hours}: recording length, not summed over camera views or modalities. \textbf{Demos}: number of episodes. \textbf{Obj.}: number of distinct objects. \textbf{Bi.}: has bimanual demonstrations. \textbf{Art.}: involves articulated objects with joint states. \textbf{Succ.}: defines success for each task. \textbf{Contact}: how hand-object (H-O) and object-object (O-O) contact labels are obtained. \emph{Proximity}: distance between fitted hand and object meshes. \emph{Sensor}: measured by a sensor worn during capture. \emph{Sim replay}: a physics simulation that re-enacts the captured motion. \emph{Live sim}: the simulation the operator acted in during the demonstration. -: not reported.}
\label{tab:dataset_comparison}
\scriptsize
\setlength{\tabcolsep}{2pt}
\resizebox{\columnwidth}{!}{%
\begin{tabular}{@{}llcccccccc@{}}
\toprule
 & & & & & & & & \multicolumn{2}{c}{Contact} \\
\cmidrule(lr){9-10}
Dataset & Source & Hours\hphantom{$^\dagger$} & Demos & Obj. & Bi. & Art. & Succ. & H-O & O-O \\
\midrule
GRAB~\cite{taheri2020grab} & mocap & \hphantom{0}3.8\hphantom{$^\dagger$} & \hphantom{0}1,335 & \hphantom{0}51 & \cmark & \xmark & \xmark & proximity & \xmark \\
HOGraspNet~\cite{cho2024hograspnet} & RGB-D + mocap & -\hphantom{$^\dagger$} & - & \hphantom{0}30 & \xmark & \xmark & \xmark & proximity & \xmark \\
DexCanvas~\cite{xu2025dexcanvas} & mocap + sim & 70.0\hphantom{$^\dagger$} & 12,000 & \hphantom{0}29 & \xmark & \xmark & \xmark & sim replay$^\ddagger$ & \xmark \\
TactiDex~\cite{ni2026tactidex} & mocap + glove & 11.8$^\dagger$ & \hphantom{00,}757 & \hphantom{0}49 & \cmark & \xmark & \xmark & sensor$^\S$ & \xmark \\
\midrule
\textbf{\method{}} & VR sim & 14.6\hphantom{$^\dagger$} & \hphantom{0}7,100 & 123 & \cmark & \cmark & \cmark & live sim & live sim \\
\bottomrule
\end{tabular}}

\vspace{2pt}
{\raggedright $^\dagger$Derived from the reported frame count and rate.\quad $^\ddagger$Described in the paper; not included in the public preview release.\quad $^\S$A 512-channel pressure-sensing glove.\par}
\vspace{-10pt}
\end{table}

%% file: floats/fig_dataset_composition.tex
\begin{figure}[t]
  \centering
   \includegraphics[width=\linewidth]{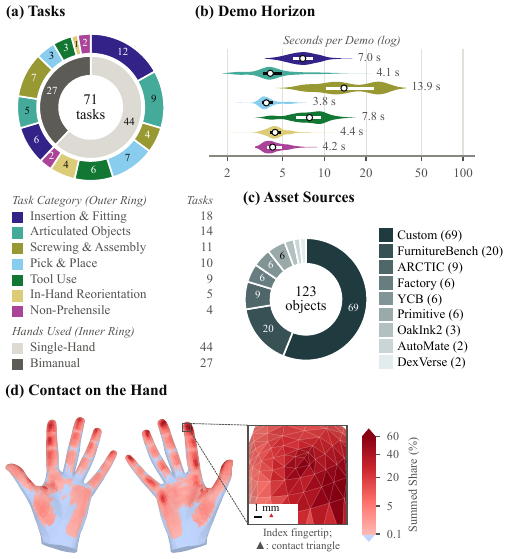}
  \caption{\footnotesize \textbf{Composition of the \method{} dataset.} (a) The 71 tasks by category (outer ring) and by number of hands used (inner ring). (b) Demonstration length per task category on a log scale, with the interquartile range shaded and the median marked and labeled. Colors follow (a). (c) Sources of the 123 objects. (d) Hand-object contact over all 7,100 demonstrations (palm view), summed over the per-category contact frequencies. Contact is recorded at 250\,Hz with 0.5\,mm resolution. }
  \label{fig:dataset_composition}
  \vspace{-10pt}
\end{figure}

%% file: floats/fig_retargeting_task.tex
\begin{figure*}[t]
    \centering
    \includegraphics[width=\textwidth]{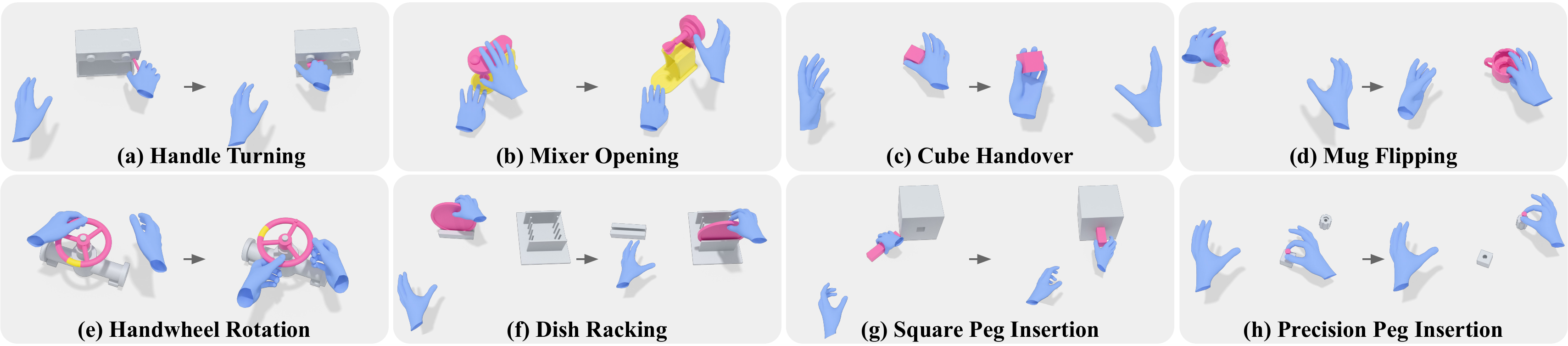}
    \caption{\footnotesize \textbf{Tasks for evaluating \method{} retargeting.} Articulated-object manipulation involves turning a handle on a fixed base (a), opening a mixer with a floating base (b), or rotating a handwheel with both hands (e). Cross-hand transfer involves a handover in both tasks (c, d), with object reorientation added in (d). Insertion difficulty increases from (f) through (h), and some demonstrations use a handover to achieve a suitable insertion angle.}
    \label{fig:retargeting_tasks}
\end{figure*}

%% file: floats/tab_retargeting_result.tex
\begin{table*}[t]
\centering
\caption{\footnotesize \textbf{Retargeting success rate (\%).} Each of 100 human demonstrations per task is retargeted once to each embodiment, and a run succeeds if the objects' final states satisfy the task's success rule. \emph{Kin.}: kinematic retargeting, where the human hand motion is mapped to the robot and replayed without optimization. \emph{SP}: SPIDER~\cite{pan2025spider}, physics-based optimization that tracks the demonstrated hand and object motion. \emph{SP+CG}: SPIDER with contact guidance, where virtual forces pull the object along its demonstrated motion during optimization. \method{}: our contact pressure-guided retargeting.}
\vspace{-5pt}
\label{tab:retarget_main}
\scriptsize
\setlength{\tabcolsep}{2.5pt}
\resizebox{\textwidth}{!}{%
\begin{tabular}{@{}l cccc c cccc c cccc c cccc@{}}
\toprule
 & \multicolumn{4}{c}{Robotiq} & & \multicolumn{4}{c}{Allegro} & & \multicolumn{4}{c}{Sharpa} & & \multicolumn{4}{c}{All Embodiments} \\
\cmidrule(lr){2-5} \cmidrule(lr){7-10} \cmidrule(lr){12-15} \cmidrule(l){17-20}
Task & Kin. & SP & SP+CG & \method{} & & Kin. & SP & SP+CG & \method{} & & Kin. & SP & SP+CG & \method{} & & Kin. & SP & SP+CG & \method{} \\
\midrule
Handle Turning   & 30 & 74           & 59 & \textbf{87} & & 57 & 73          & 75 & \textbf{100} & & 76 & 94           & 85 & \textbf{99} & & 54 & 80          & 73 & \textbf{95} \\
Mixer Opening    & 62 & 41           & 94 & \textbf{96} & & 44 & 65          & 65 & \textbf{93}  & & 75 & 89           & 94 & \textbf{96} & & 60 & 65          & 84 & \textbf{95} \\
Cube Handover  & 39 & 0            & 0  & \textbf{96} & & 14 & 2           & 0  & \textbf{23}  & & 30 & 8            & 0  & \textbf{86} & & 28 & 3           & 0  & \textbf{68} \\
Mug Flipping      & 14 & 21           & 4  & \textbf{84} & & 15 & 29          & 10 & \textbf{53}  & & 19 & 35           & 12 & \textbf{73} & & 16 & 28          & 9  & \textbf{70} \\
Handwheel Rotation & 0  & 1            & 90 & \textbf{94} & & 2  & 47          & 79 & \textbf{83}  & & 0  & 91           & 88 & \textbf{93} & & 1  & 46          & 86 & \textbf{90} \\
Dish Racking     & 32 & 0            & 6  & \textbf{64} & & 23 & 2           & 4  & \textbf{50}  & & 44 & 4            & 4  & \textbf{69} & & 33 & 2           & 5  & \textbf{61} \\
Square Peg Insertion & 0  & 0            & 0  & \textbf{88} & & 0  & 0           & 0  & \textbf{16}  & & 0  & 0            & 0  & \textbf{36} & & 0  & 0           & 0  & \textbf{47} \\
Precision Peg Insertion & 24 & 0            & 0  & \textbf{95} & & 0  & 0           & 0  & \textbf{24}  & & 0  & 0            & 0  & \textbf{40} & & 8  & 0           & 0  & \textbf{53} \\
\midrule
All Tasks   & 25.1 & 17.1 & 31.6 & \textbf{88.0} & & 19.4 & 27.2 & 29.1 & \textbf{55.3} & & 30.5 & 40.1 & 35.4 & \textbf{74.0} & & 25.0 & 28.2 & 32.0 & \textbf{72.4} \\
\bottomrule
\end{tabular}%
}
\vspace{-10pt}
\end{table*}

%% file: floats/fig_retarget_one_demo.tex
\begin{figure}[t]
    \centering
    \includegraphics[width=0.9\linewidth]{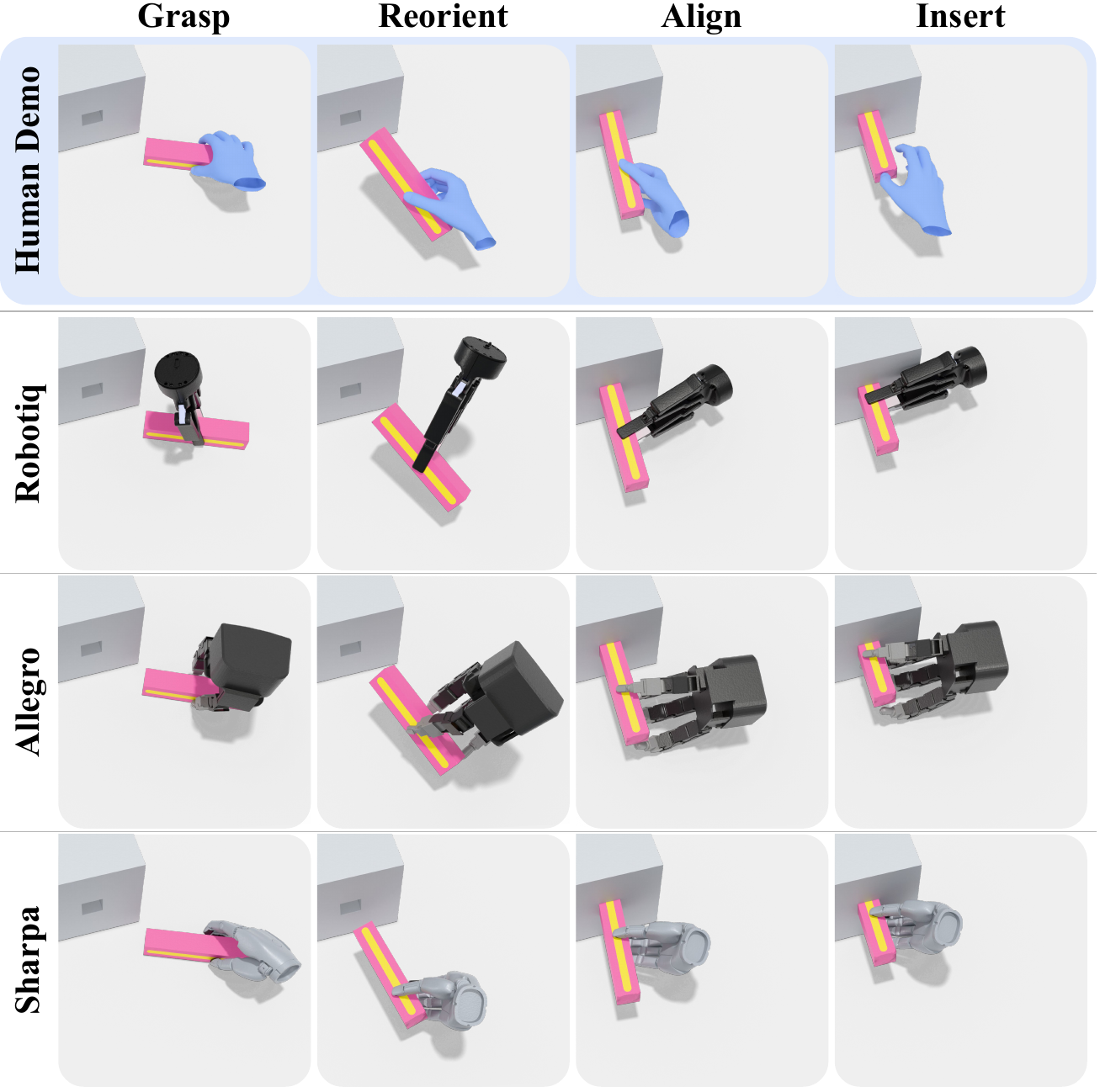}
    \vspace{-4pt}
    \caption{\footnotesize \textbf{Example retargeting output.} \method{} retargets a human demonstration of \textit{Square Peg Insertion} to different embodiments using the same pipeline settings. Each column shows the executed robot rollouts at the same stage of the task.}
    \label{fig:retargeting_one_demo}
    
\vspace{-10pt}
\end{figure}

%% file: floats/tab_policy_learning.tex
\begin{table}[t]
\centering
\caption{\footnotesize \textbf{Policy success rate (\%)} on unseen object configurations and perturbed physics. Each entry is the mean $\pm$ sample standard deviation over three seeds, with 300 trials per seed. Bold marks the highest mean for each task and embodiment.}
\label{tab:policy}
\scriptsize
\setlength{\tabcolsep}{3pt}
\begin{tabular*}{\columnwidth}{@{\extracolsep{\fill}}llcccc@{}}
\toprule
Task & Embodiment & BC & CHORD & Motion RL & Contact RL \\
\midrule
Handle & Robotiq & $80.4\pm2.4$ & $2.3\pm0.0$ & $98.1\pm0.8$ & $\boldsymbol{99.0\pm0.3}$ \\
Turning & Allegro & $62.0\pm2.1$ & $1.9\pm0.4$ & $95.1\pm2.5$ & $\boldsymbol{96.8\pm1.2}$ \\
        & Sharpa & $60.4\pm2.6$ & $4.7\pm0.6$ & $\boldsymbol{98.3\pm0.9}$ & $98.1\pm0.5$ \\
\midrule
Mixer & Robotiq & $30.3\pm1.2$ & $1.2\pm0.5$ & $47.4\pm1.1$ & $\boldsymbol{51.4\pm4.0}$ \\
Opening & Allegro & $10.3\pm1.5$ & $1.7\pm0.7$ & $44.7\pm12.5$ & $\boldsymbol{53.6\pm19.6}$ \\
        & Sharpa & $13.3\pm2.6$ & $0.8\pm0.4$ & $64.6\pm2.9$ & $\boldsymbol{70.4\pm7.0}$ \\
\midrule
Mug & Robotiq & $22.2\pm1.1$ & $1.2\pm0.5$ & $29.6\pm2.6$ & $\boldsymbol{34.1\pm1.9}$ \\
Flipping & Allegro & $11.4\pm1.9$ & $2.3\pm0.9$ & $16.8\pm2.8$ & $\boldsymbol{22.0\pm2.3}$ \\
         & Sharpa & $4.2\pm2.2$ & $0.8\pm0.4$ & $\boldsymbol{7.9\pm1.7}$ & $7.4\pm2.0$ \\
\midrule
Dish & Robotiq & $33.7\pm1.2$ & $3.8\pm1.1$ & $41.2\pm2.4$ & $\boldsymbol{46.0\pm2.1}$ \\
Racking & Allegro & $30.4\pm2.9$ & $2.9\pm0.8$ & $36.9\pm3.1$ & $\boldsymbol{42.7\pm2.7}$ \\
        & Sharpa & $36.6\pm2.6$ & $4.4\pm1.3$ & $44.1\pm2.2$ & $\boldsymbol{47.3\pm3.4}$ \\
\bottomrule
\end{tabular*}
\vspace{-10pt}

\end{table}

%% file: appendix_arxiv.tex
\FloatBarrier
\section{\method{} Dataset}
\label{supp:dataset}

\subsection{Human Demonstration Collection Setup}
\label{supp:collection}

Sec.~\ref{sec:vr-demo} describes the collection pipeline. This section provides the detailed settings.

\paragraph{Software and hardware.}
Operators wear a Meta Quest 3 or Quest 3S headset, streamed over CloudXR with H.264 encoding. The simulation runs in Isaac Lab 3.0 and Isaac Sim 6.0 with the Newton 1.5.1 physics engine (Warp 1.16, MuJoCo-Warp 3.11) on a single NVIDIA GeForce RTX 4090 or 5090 GPU.

\paragraph{Tracked-to-target hand mapping.}

\begin{figure}[h!]
    \centering
    \includegraphics[width=0.5\linewidth]{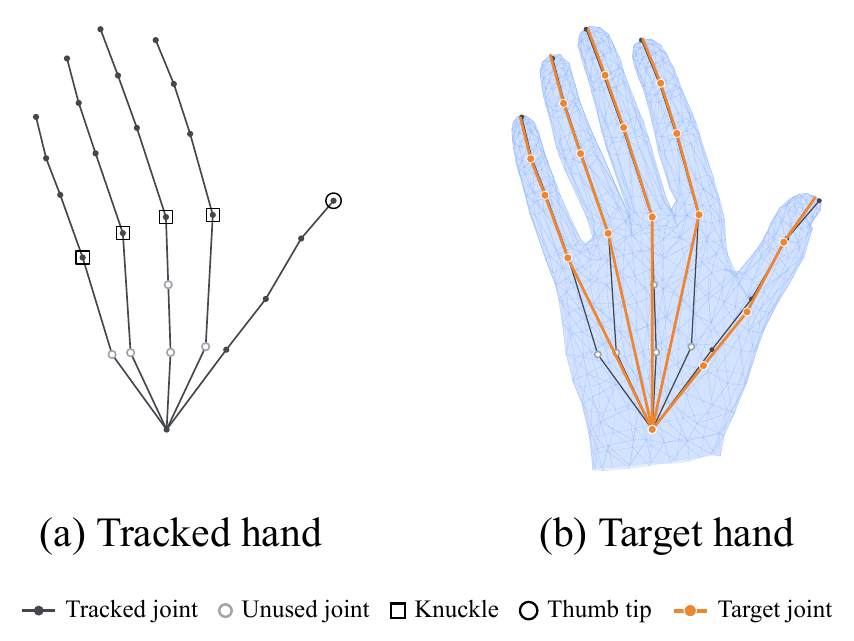}
    \caption{\footnotesize\textbf{Joint correspondence between the tracked and the target hand.} (a) The 26 OpenXR joints from the headset's hand tracking. The palm and the four finger metacarpal joints drive no bone. The four knuckles set the wrist orientation, and the thumb tip is the target for bending the thumb. (b) The target hand at the same frame, overlaid on the tracked joints after a rigid alignment at the wrist and knuckles.}
    \label{fig:supp_hand_mapping}
\end{figure}

As described in Sec.~\ref{sec:vr-demo}, the demonstration collection pipeline uses three hand representations: the \emph{tracked hand} reported by the headset, the \emph{target hand} that specifies the desired pose, and the \emph{simulated hand} that physically interacts with objects. Fig.~\ref{fig:supp_hand_mapping} illustrates the mapping from the tracked OpenXR hand to the target MANO hand~\cite{MANO2017}. The target uses the mean MANO shape, with bone lengths calibrated once to match the OpenXR skeleton. This mapping is shared across operators and requires no operator-specific recalibration. Each target finger bone receives the rotation of its corresponding tracked joint. The tracked palm joint and four finger metacarpal joints are omitted because MANO has no corresponding bones. The wrist orientation is fitted to the four tracked knuckles, and the thumb pose is adjusted to align its tip with the tracked thumb tip. Across the demonstration shown in Fig.~\ref{fig:supp_hand_mapping}, the median distance between corresponding target and tracked finger joints is 0.6\,mm. The thumb joints differ by 3 to 10\,mm because the thumb is adjusted to prioritize fingertip alignment.

\paragraph{Collision geometry and contact.}

\begin{figure}[h!]
    \centering
    \includegraphics[width=0.7\linewidth]{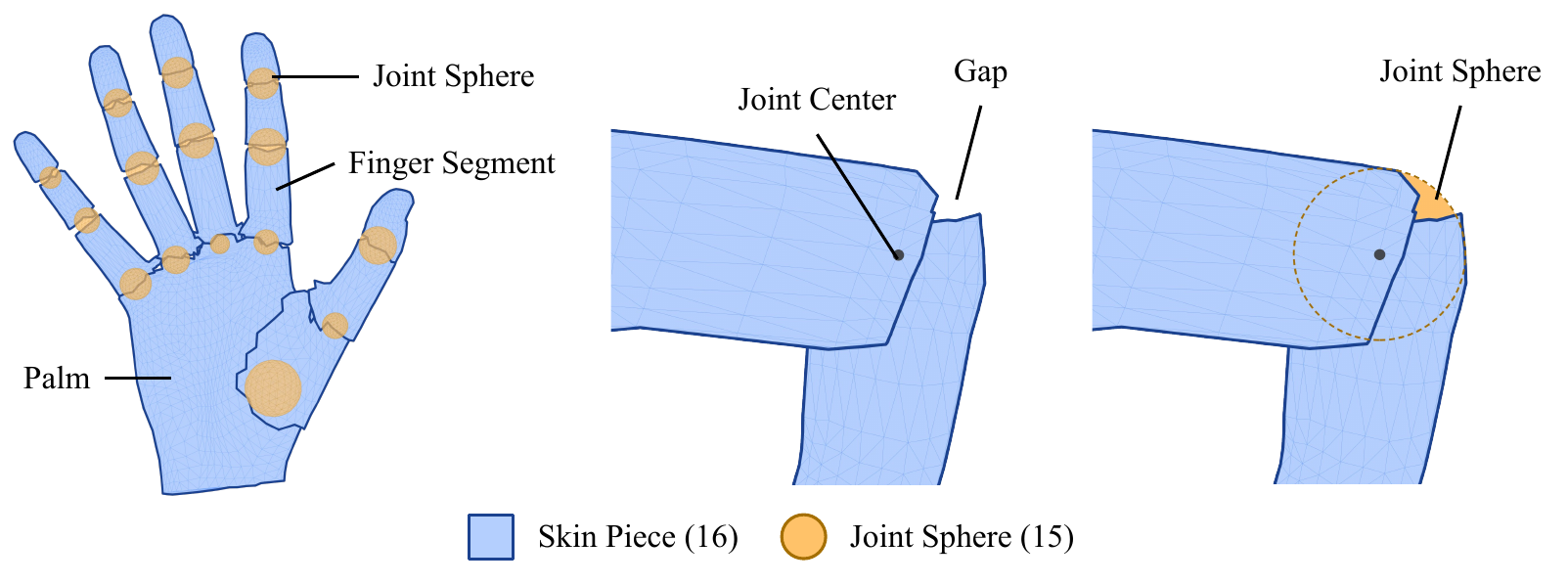}
    \caption{\footnotesize\textbf{Collision geometry of the simulated hand.} Left, the 16 rigid skin pieces and 15 joint spheres. Middle, a bent finger joint without its sphere, where a gap opens between the two pieces on the back. Right, the same joint with its sphere to fill the gap.}
    \label{fig:supp_hand_collision}
\end{figure}

The simulated hand has the same joint structure as the target hand: a free wrist and 15 three-axis finger joints. Its collision geometry, shown in Fig.~\ref{fig:supp_hand_collision}, is constructed from the MANO skin, split into 16 rigid pieces: one palm and three segments per finger. Each piece moves with its corresponding bone. As the fingers bend, gaps would open between adjacent pieces on the back of each joint (Fig.~\ref{fig:supp_hand_collision}, middle). To fill these gaps, a sphere is added at each of the 15 finger joints, centered on the joint and sized to cover the gap while staying within the finger's surface (Fig.~\ref{fig:supp_hand_collision}, right). All 31 collision meshes use hydroelastic contact, which produces a pressure distribution over each contact area. The table and a few fixed support parts instead use rigid point contact. Collisions between the two hands are disabled. The solver and friction settings are shared across all 71 tasks and are listed in Table~\ref{tab:supp_collection}.

\paragraph{Simulated hand control.}
PD controllers drive the wrist and finger joints of the simulated hand towards the target pose. When contact with an object stops a simulated finger before it reaches its target, the PD controller acts on the remaining pose error, which presses the finger into the object and produces grip force (Fig.~\ref{fig:data_collection}(c)). Table~\ref{tab:supp_collection} lists the PD gains and force and torque limits.

\begin{table}[h!]
\centering
\caption{\footnotesize\textbf{Simulation settings for demonstration collection.} These settings are identical for all 71 tasks.}
\label{tab:supp_collection}
\small
\begin{tabular}{@{}ll@{}}
\toprule
Setting & Value \\
\midrule
Physics rate, substeps & 250\,Hz, 1 \\
Contact model & hydroelastic, $k_h = 10^{11}$\,Pa/m, 0.5\,mm voxels \\
Solver & MuJoCo-Warp, implicit-fast integrator, 100 iterations \\
Friction & elliptic cones with torsional coefficient 0.01, hand and table 1.0, objects 0.06-1.0, larger value per pair \\
Hand mass & 0.45\,kg per hand, gravity compensated \\
Finger PD & 10\,N\,m/rad, 0.14\,N\,m\,s/rad, armature 0.002, effort limit 5\,N\,m per axis \\
Wrist PD, translation & 2400\,N/m, 66\,N\,s/m, spring force limited to 60\,N \\
Wrist PD, rotation & 12.1\,N\,m/rad, torque limited to 6\,N\,m \\
\bottomrule
\end{tabular}
\end{table}

\paragraph{Recording procedure.}
Each reset generates a new scene layout by uniformly sampling object positions within the workspace reachable by a bimanual robot and yaw angles within \(\pm 180^\circ\) for free objects and \(\pm 30^\circ\) for fixtures. Layouts with overlapping objects are rejected and redrawn, so layouts stay uniform over the non-overlapping ones. Operators use left-hand pinch gestures to control recording. A palm-up pinch arms the recorder, and recording starts after the operator releases the pinch and both hands remain still for 0.3\,s. Recording ends automatically once the task's success condition has been continuously satisfied for 2\,s, preventing momentary successes from being counted. The operator can save the demonstration and arm the next recording with another palm-up pinch, or discard it with a palm-down pinch. A palm-down pinch during recording aborts the current attempt. After every save, discard, or abort, the scene resets, with no object touching either hand at the start of the next demonstration.

\subsection{Tasks and Success Rules}
\label{supp:task_list}

\begin{figure}[h!]
    \centering
    \includegraphics[width=\linewidth]{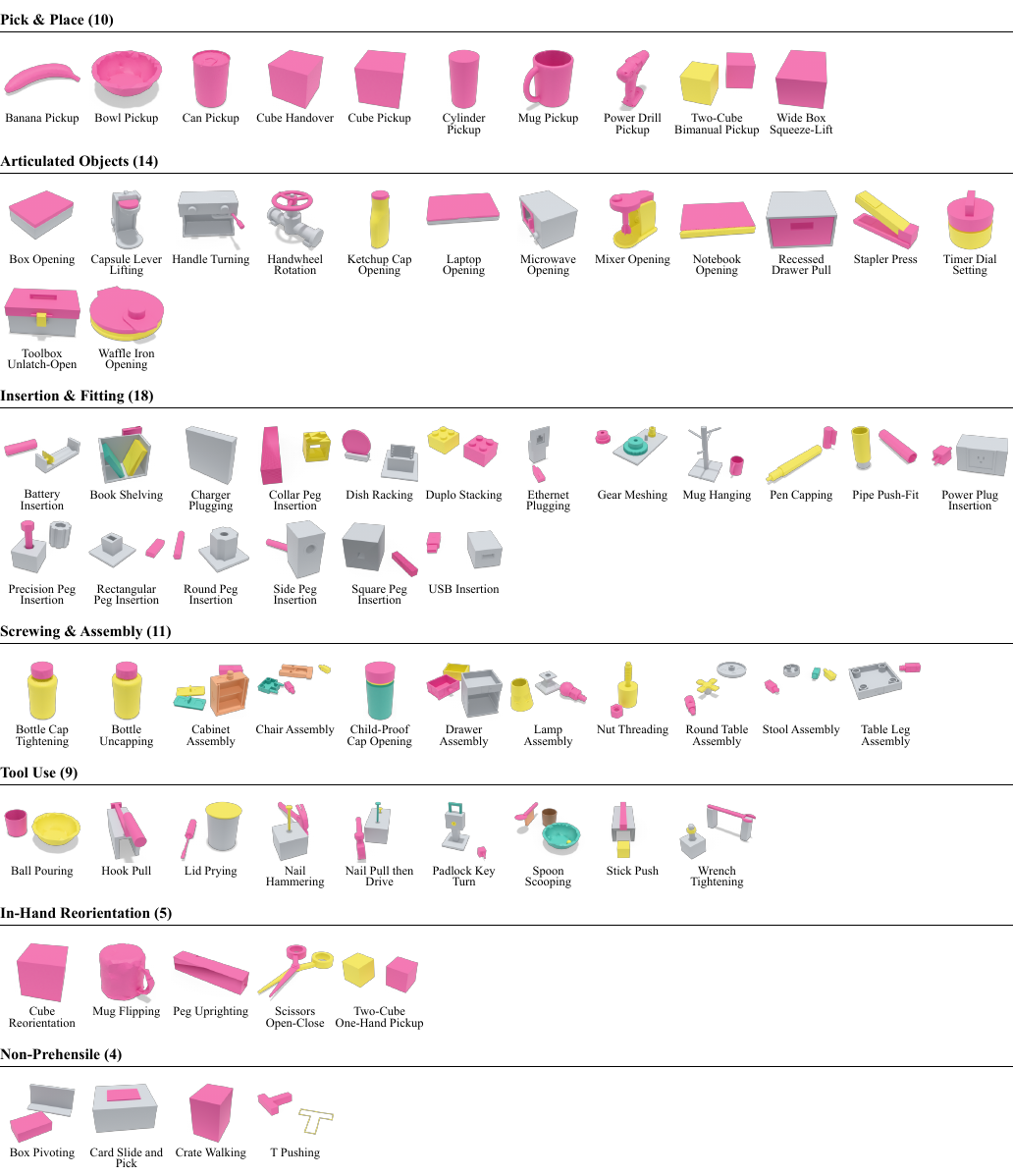}
    \caption{\footnotesize\textbf{Objects of all 71 tasks.} Each tile shows the initial scene of one demonstration, before any contact. Fixed parts are shown in gray. Tiles are not to scale relative to each other, and in some tiles the spacing between objects is reduced so that small parts remain visible.}
    \label{fig:supp_task_setups}
\end{figure}

Fig.~\ref{fig:supp_task_setups} shows the objects of all 71 tasks, grouped by category. Table~\ref{tab:supp_tasks} lists the success rule of each task, the number of demonstrations in which both hands touch objects, and whether object-object contact occurs.

\input{floats/tab_supp_tasks}

\FloatBarrier
\section{\method{} Retargeting}
\label{supp:method}

Sec.~\ref{sec:retargeting} describes the \method{} retargeting pipeline. This section gives the implementation details it leaves out. Secs.~\ref{supp:setup} and \ref{supp:windows} describe the simulation setup and when the robot optimizes, approaches, and releases, and Secs.~\ref{supp:grasp_init}-\ref{supp:mppi} follow the paragraphs of Sec.~\ref{sec:retargeting} in order. Apart from the robot-specific settings in Table~\ref{tab:supp_embodiments}, every parameter is the same for all tasks, demonstrations, and embodiments.

\subsection{Simulation and Robot Embodiments}
\label{supp:setup}

Retargeting runs in the same simulator as data collection, with the same physics rate, solver, and contact model (Table~\ref{tab:supp_collection}). For each demonstration, we restore the recorded scene with the objects in their initial poses and replace the simulated human hand with a robot hand. Table~\ref{tab:supp_embodiments} lists the three embodiments with their finger and wrist drives. The robot receives wrist and finger joint commands at 50\,Hz, each held for five physics steps, and robot self-collision is active throughout.

\begin{table}[h!]
\centering
\caption{\footnotesize\textbf{Robot embodiments.} Drives, contact pads, and self-collision pairs of the three hands. Allegro and Sharpa share one untuned finger drive. Its effort limit equals the Allegro motor limit in Isaac Lab~\cite{mittal2025isaac}, and its stiffness and damping lie within the per-joint ranges of Sharpa's official model. The Robotiq 2F-140 drive gives a grip force of about 100\,N, within the gripper's rated 10-125\,N. Each hand is mounted on a floating wrist under PD control. The wrist gains scale with $\max(1, \text{hand mass}/0.5\,\mathrm{kg})$ so that heavier hands track equally well, and the force and torque limits are 60\,N and 3.52\,N\,m per axis for all hands. Wrist values give translation first and rotation second. Baselines use the same hand models and drives.}
\label{tab:supp_embodiments}
\small
\setlength{\tabcolsep}{4pt}
\begin{tabular}{@{}lccc@{}}
\toprule
 & Robotiq & Allegro & Sharpa \\
\midrule
Actuated finger joints & 1 & 16 & 22 \\
Contact pads (max.\ $P$) & 2 & 4 & 5 \\
Finger stiffness (N\,m/rad) & 300 & 8 & 8 \\
Finger damping (N\,m\,s/rad) & 1.0 & 0.3 & 0.3 \\
Finger effort limit (N\,m) & 10 & 0.7 & 0.7 \\
Wrist stiffness (N/m, N\,m/rad) & 2000, 200 & 7140, 714 & 4980, 498 \\
Wrist damping (N\,s/m, N\,m\,s/rad) & 200, 20 & 714, 71.4 & 498, 49.8 \\
Self-collision pairs & 35 & 120 & 351 \\
\bottomrule
\end{tabular}
\end{table}

\subsection{Contact Windows and Timing}
\label{supp:windows}

A human hand is retargeted if its longest contact with an object lasts at least 0.2\,s and it contributes at least 5\% of the two hands' contact impulse. A frame is in contact when the recorded hydroelastic contact between that hand and an object is nonempty. We extend each contact segment by 0.3\,s on both sides and merge overlapping segments, so two contacts less than 0.6\,s apart share one contact window. The optimization runs only within these windows. Outside them, the robot wrist follows the human wrist, smoothed over 0.4\,s, through the same hand mapping as the kinematic baseline (Sec.~\ref{supp:kin_baseline}). Over the 2.5\,s before each window, this path is gradually offset to end at the initial grasp (Sec.~\ref{supp:grasp_init}), and the fingers close over the 0.3\,s that end at the human's first contact. After the last contact, the fingers open over 0.3\,s. If the human touches the object within the first 3.3\,s, we hold the first frame at the start so that the approach and closure have time to finish.

\subsection{Grasp Initialization}
\label{supp:grasp_init}

\paragraph{Grasp proposals.}
For each window, we sum the recorded loads per object surface region, blur them with a 20\,mm Gaussian, and normalize them into the human load map $h(\mathbf{p})$. Proposals come from three sources. The first applies 8 rolls about the approach axis to the human wrist pose at first contact. The second shifts the kinematic reference onto the human's pressure centroid and applies 8 rolls and tilts. The third refines 16 seeds with a cross-entropy search. Each pad then targets the surface point within 4\,cm that maximizes $h(\mathbf{p}) - d/(2\,\mathrm{cm})$, where $d$ is the distance from the pad, and contact inverse kinematics (Sec.~\ref{supp:contact_vars}) fits the hand to these targets. Beyond the joint limit and collision checks, we discard a proposal if a pad ends more than 5\,mm from its target, if a pad lands where the object touches another object during the window, or if its wrench coverage is below 0.5. Wrench coverage measures how well friction cones at the pads ($\mu = 0.8$) reproduce the load-weighted contact wrenches of the regions the human loaded.

\paragraph{Proposal score.}
We score each proposal by
\begin{equation}
\begin{aligned}
s ={}& 2.0\,m + 1.5\,f + 1.5\,\bar{h} + 3.0\,c + 1.0\,(1 - \alpha/25^\circ)\\
&+ 3.0\,(1 - \theta/\pi) + 1.5\,(1 - \min(e_p/10\,\mathrm{cm}, 1)) + 2.0\,(1 - \min(e_q/0.6\,\mathrm{rad}, 1)).
\end{aligned}
\label{eq:supp_score}
\end{equation}
The first five terms measure how well the pads can hold the object and cover the human's load. The grip margin is
\begin{equation}
m = 1 - \frac{\max_k F_{\min}(1.5\,\mathbf{w}_k)}{\sum_j F_j^{\max}},
\label{eq:supp_margin}
\end{equation}
where $\mathbf{w}_k$ is the wrench the hand must apply at frame $k$ of the window to move the object as recorded, $F_{\min}(\mathbf{w})$ is the smallest total normal force with which friction cones at the pads produce $\mathbf{w}$, found by a linear program, and $F_j^{\max}$ is the force limit of pad $j$. The factor 1.5 is a safety margin. A grasp with $m = 1$ holds the object without effort, one with $m = 0$ needs all of its force capacity, and $m = -1$ if the pads cannot produce the wrench at all. $f$ is the smallest fraction of a pad that lies flat on the surface, $\bar{h}$ is the mean human load at the pad targets, $c$ is the wrench coverage, and $\alpha$ is the misalignment of opposing pad normals. The last three terms measure similarity to the human hand. $\theta$ and $e_p$ are the median wrist rotation and position differences in the object frame, and $e_q$ is the RMS joint distance to the kinematic reference.

\paragraph{Rollout screening.}
We simulate each of the eight best proposals over the whole task in four of the 32 parallel simulator copies. A proposal's screening cost is its median rollout objective (Sec.~\ref{supp:objective}), plus penalties for copies in which no opposed pair of pads touches the object and for human load that no touching pad covers. Before object-object contact, we also check that the grasp still holds the object in at least 8 of the 32 copies, and otherwise increase the closure or fall back to the next proposal.

\paragraph{Reference retiming.}
If the screening rollouts lag behind the reference or the object slips in the hand, we slow the reference locally by the square root of the ratio of lag or slip to its tolerance and screen the proposals again. The tolerances are 10\,mm and 0.1\,rad for wrist lag and 0.03\,m/s and 0.35\,rad/s for in-hand object slip. Each round slows the reference by at most $3\times$, and the total slowdown is at most $6\times$ over at most five rounds, or $4\times$ when both hands act on the same object.

\subsection{Contact-Space Parameterization}
\label{supp:contact_vars}

Table~\ref{tab:supp_contact_vars} lists the $2P+2$ contact variables of a grasp and the base noise scale with which MPPI perturbs each. Contact inverse kinematics maps the pad targets to a wrist pose and finger joints with four Gauss-Newton steps of weighted least squares, with errors scaled by 2\,mm for pad position, 0.5 for pad normal, and 0.05\,rad for roll. It accepts a solution if every pad lies within 4\,mm of its target. By default, finger closure presses the pads $\mathrm{clip}(1.5\,F_{\mathrm{need}}/(P k), 5, 40)$\,mm into the surface, where $F_{\mathrm{need}}$ is the normal force needed to hold the object and $k$ is the pad contact stiffness. The first grasp increment comes 0.3\,s after first contact and later ones every 0.5\,s, each with half the base noise. Each release adds a 3-D wrist retreat ($\sigma = 0.1$\,m) and an opening fraction. Wrist residuals every 0.5\,s ($\sigma = 6$\,mm and 0.03\,rad) allow small corrections within a window.

\begin{table}[!htbp]
\centering
\caption{\footnotesize\textbf{Contact variables of one grasp.} A grasp with $P$ contact pads has $2P+2$ variables. $\sigma$ is the base noise scale with which MPPI perturbs each variable.}
\label{tab:supp_contact_vars}
\small
\begin{tabular}{@{}lcl@{}}
\toprule
Variable & Count & $\sigma$ \\
\midrule
Shift of the whole contact pattern & 2 & spread of the human load within 5\,cm, 3-12\,mm \\
Offset of each non-reference pad & $2(P-1)$ & spread of the human load within 3\,cm, 1-3\,mm \\
Roll about the squeeze axis & 1 & 0.15\,rad \\
Finger closure beyond touch & 1 & 0.1\,rad \\
\bottomrule
\end{tabular}
\end{table}

\subsection{Contact Pressure-Guided Sampling}
\label{supp:pressure}

We divide the object surface into 160 regions by $k$-means. The load $L_{g,r}$ in Eq.~\ref{eq:pressure} sums the recorded contact force on region $r$, median filtered over five frames, over the frames of set $g$. These are the first 0.3\,s of contact for an initial grasp and $\pm 0.25$\,s around an increment. Candidate regions lie within 4\,cm of the grasp center, with normals within $45^\circ$ of the squeeze axis. At MPPI iteration $i$, the locality is $h_g = \max(2\sigma_g, 4\,\mathrm{mm})\cdot\max(0.55^{i}, 0.3)$, where $\sigma_g$ is the base noise of the shift. The demonstration weight in Eq.~2 of the main paper is
\begin{equation}
\rho_g = \max\!\left(0.15,\, \frac{0.7}{1 + n_g/2}\right),
\label{eq:supp_rho}
\end{equation}
where $n_g$ counts the MPPI updates of set $g$. The 0.15 floor keeps the demonstration in the proposal throughout. The elite proposal $q_g^{\mathrm{elite}}$ is a diagonal Gaussian fitted to the shifts of the 8 lowest-cost samples of the previous update.

\subsection{Rollout Objective}
\label{supp:objective}

In Eq.~\ref{eq:objective}, $w_{\mathrm{term}} = 7.5$, and the terminal cost averages the relative-pose term over the last five frames of the horizon. The relative-pose term compares the object's pose relative to the table and to every object it approaches within 10\,cm,
\begin{equation}
\ell_{\mathrm{rel}} = \frac{1}{|B|}\sum_{b \in B}\Big[\psi\!\Big(\frac{\Delta p_b}{\sigma_{p,b}}\Big) + 0.5\,\psi\!\Big(\frac{\Delta\theta_b}{\sigma_{\theta,b}}\Big)\Big], \qquad \psi(x) = \sqrt{1+x^2} - 1,
\label{eq:supp_rel}
\end{equation}
where $\Delta p_b$ and $\Delta\theta_b$ are the position and rotation errors relative to body $b$, accounting for object symmetry. The tolerances tighten with the demonstrated clearance $d_b$ to $b$, as $\sigma_{p,b} = 2\,\mathrm{mm} + 0.1\,d_b$ and $\sigma_{\theta,b} = \min(2^\circ + 1.6^\circ/\mathrm{cm}\cdot d_b,\, 20^\circ)$. Table~\ref{tab:supp_objective} lists the weights of all per-frame terms. After a release, extra motion of the released object costs $5\,[\psi(\Delta p/1\,\mathrm{cm}) + 0.5\,\psi(\Delta\theta/0.1\,\mathrm{rad})]$ per frame, and lingering robot contact costs 20 per frame. The grasp penalty is $R = 5\,\phi_{\mathrm{opp}} + 20\sum \max(0, x_{\mathrm{sq}})$, where $\phi_{\mathrm{opp}}$ is the fraction of held frames without an opposed pair of touching pads and $x_{\mathrm{sq}}$ are the closure variables. When both hands act on the same object, the combined cost is $\tfrac{1}{2}(J^{\mathrm{L}} + J^{\mathrm{R}}) + R^{\mathrm{L}} + R^{\mathrm{R}}$.

\begin{table}[!htbp]
\centering
\caption{\footnotesize\textbf{Per-frame terms of the rollout objective.} Each term compares the simulated rollout with the demonstration at the same time and is multiplied by its weight $w_k$. Object-object (O-O) terms apply only where object-object contact was recorded, and use relative load distributions and unit directions rather than force magnitudes.}
\label{tab:supp_objective}
\small
\begin{tabular}{@{}lcl@{}}
\toprule
Term & $w_k$ & Measures \\
\midrule
Relative pose & 1.5 & Eq.~\eqref{eq:supp_rel} \\
Other objects & 5 & position error of other moved objects beyond 1\,cm \\
Articulation & 20 & joint angle error of articulated objects \\
Missing contact & 20 & no robot contact while the human touches \\
Early O-O contact & 2 & object closer to the other object than demonstrated \\
O-O gap & 1 & distance of demonstrated contact points from the other surface \\
O-O load share & 5 & difference of contact load distributions \\
O-O force and moment direction & 5 each & angle between unit force and moment directions \\
Insertion depth & 1000\,m$^{-1}$ & shortfall behind the demonstrated depth \\
Penetration & 100\,m$^{-1}$ & penetration beyond 3\,mm \\
Environment contact & 5 & robot load on the table and fixtures \\
\bottomrule
\end{tabular}
\end{table}

\subsection{Receding-Horizon MPPI}
\label{supp:mppi}

Each replanning step runs three MPPI iterations with 32 candidates, one per simulator copy. At iteration $i$, the noise is $0.3\cdot 0.55^{i}$ times the base scale. In Eq.~\ref{eq:mppi}, $\lambda = 0.2\,(\mathrm{median}_j J_j - J_{\min})$, $\gamma = 0.5$, and $D$ is the mean squared deviation from the nominal plan in units of the base noise. After each step, we write the state of one copy to all copies, so every step starts from the executed state. Between grasp closure and the start of the demonstrated object motion, a demonstrated-contact check runs over the last six control steps (0.12\,s) of each executed segment. If no opposed pair of pads touches, or a pad's normal force is below twice its share of the force needed to hold the object, we increase the grasp closure by 0.02-0.08\,rad for the next update. With two robot hands, each hand has its own windows, proposals, and variables, and both share one MPPI update.

\subsection{Evaluation Protocol}
\label{supp:protocol}

Every run uses random seed 0 and 32 simulator copies. After the demonstration ends, we hold the last command for 1.5-2.5\,s so that the scene settles, and evaluate the task's success rule (Table~\ref{tab:supp_tasks}) on the final state. A run that finds no feasible grasp, exceeds its time limit, or crashes counts as a failure, but no run in our evaluation reached its time limit.

\FloatBarrier
\section{Retargeting Baselines}
\label{supp:baselines}

Sec.~\ref{sec:retarget_eval} introduces the two baselines. Both use the robot models and drives in Table~\ref{tab:supp_embodiments}, hold the last command for the same time as \method{} after the demonstration ends, and are judged by the same task success rule (Sec.~\ref{supp:protocol}).

\subsection{Kinematic Retargeting Baseline}
\label{supp:kin_baseline}

Kinematic retargeting uses only the recorded hand motion, with no object information and no search. We send its commands at 50\,Hz to the same simulated scene as \method{}, with robot self-collision active, and retarget the same human hands (Sec.~\ref{supp:windows}).

\paragraph{Multi-finger hands.}
At every frame, we align the robot palm frame with the human's and place the robot knuckle center on the human's index-to-pinky knuckle center. Each robot fingertip targets the human's wrist-to-fingertip vector, scaled by the ratio of robot to human finger length. Bounded least squares then solves for the finger joints and a wrist offset of at most 6\,cm and 0.35\,rad, with fingertip residuals weighted by $100\,\mathrm{m}^{-1}$, a regularizer on the wrist offset of $30\,\mathrm{m}^{-1}$ and $1\,\mathrm{rad}^{-1}$, and the joint limits as bounds. Each frame starts from the previous solution. We smooth the wrist trajectory with a 9-frame Hann window and the joint trajectory with a 5-frame Hann window.

\paragraph{Parallel gripper.}
The two pads follow the human thumb tip and the index or middle fingertip, whichever stays closer to the thumb over the demonstration. The opening is the thumb-to-fingertip distance minus 16\,mm for the thickness of the two human finger pads, clipped to the gripper's range. The closing axis is the thumb-to-fingertip direction in the human wrist frame, smoothed over 0.3\,s, and the approach axis is perpendicular to it and points as far down as the closing axis allows.

\subsection{SPIDER Baseline}
\label{supp:spider}

SPIDER~\cite{pan2025spider} retargets human hand-object demonstrations by sampling-based optimization in MuJoCo-Warp. We use its public implementation\footnote{\url{https://github.com/facebookresearch/spider}, commit \texttt{7123845}.} with small additions that load our scenes and robot models, guide hinge angles, and hold the last command after the demonstration ends. For each demonstration, the scene reproduces the recorded objects, fixtures, masses, and inertias, with fixed parts welded in place. SPIDER decomposes the recorded collision shapes into convex parts with CoACD, maps the recorded wrist and fingertip keypoints to the robot with its own inverse kinematics, and refines the result by sampling. It infers contact from fingertip proximity and does not use the recorded pressure. For the Robotiq gripper, SPIDER's inverse kinematics maps the thumb tip to one pad and the middle fingertip to the other. As in SPIDER's default setup, the hand does not collide with the table.

\paragraph{Configurations.}
By default settings, Sec.~\ref{sec:retarget_eval} means the configuration files released with SPIDER, used without changes. The repository provides one such configuration for each dataset SPIDER was evaluated on. We use the configurations for OakInk2~\cite{zhan2024oakink2}, the dataset in SPIDER's quick-start examples and the closest to ours, with one or two hands manipulating tabletop objects. SPIDER uses the original OakInk2 configuration (\texttt{oakink\_origin.yaml}), whose settings match the base results released in the repository. SPIDER+CG uses the OakInk2 configuration with contact guidance (\texttt{oakink\_act.yaml}). We use both configurations as released, without tuning them for our tasks. Table~\ref{tab:supp_spider} lists the parameter values. Contact guidance adds virtual actuators that pull the object toward its demonstrated pose. Their gains decay by a factor of 0.8 per optimization iteration and are zero in the final rollout, so no virtual force acts on the evaluated trajectory.

\paragraph{Articulated objects.}
SPIDER's guidance assumes a free object. For \textit{Handle Turning} and \textit{Handwheel Rotation}, we keep the hinge, weld the hinge base in place, and run SPIDER with hands on the hinged part. SPIDER+CG then guides the hinge angle with a single virtual actuator in place of the six free-body ones.

\begin{table}[h!]
\centering
\caption{\footnotesize\textbf{SPIDER settings.} SPIDER uses the original OakInk2 configuration and SPIDER+CG the OakInk2 configuration with contact guidance, both released with the SPIDER code. Unlisted settings are SPIDER's defaults.}
\label{tab:supp_spider}
\small
\setlength{\tabcolsep}{4pt}
\begin{tabular}{@{}lcc@{}}
\toprule
Setting & SPIDER & SPIDER+CG \\
\midrule
Samples per iteration & 1024 & 1024 \\
Temperature & 1.0 & 1.0 \\
Max.\ iterations & 32 & 32 \\
Early stop (improvement, steps) & 1\%, 2 & off \\
Planning horizon (s) & 2.0 & 0.4 \\
Knot spacing (s) & 0.4 & 0.1 \\
Control step (s) & 0.4 & 0.05 \\
Simulation step (s) & 0.01 & 0.005 \\
Joint noise (rad) & 0.03 & 0.02 \\
Wrist noise (m, rad) & 0.01, 0.01 & 0.005, 0.01 \\
Noise scale, first and last knot & 0.5, 1.0 & 1.0, 1.0 \\
Final noise scale & 0.1 & 0.3 \\
Wrist weight (position, rotation) & 0.1, 0.03 & 0.3, 0.3 \\
Object weight (position, rotation) & 1.0, 0.3 & 1.0, 1.0 \\
Joint weight & 0.003 & 0.003 \\
Guidance gain (position, rotation) & - & 10, 0.3 \\
Guidance decay per iteration & - & 0.8 \\
\bottomrule
\end{tabular}
\end{table}

\FloatBarrier
\section{\method{} Policy Learning}
\label{supp:policy}

This section gives the details behind the policy-learning results in Sec.~\ref{sec:policy_eval}, covering the training data, the policy's observations and actions, behavior cloning, the contact and motion rewards, fine-tuning, the CHORD baseline, and the training and evaluation conditions.

\subsection{Training Data}
\label{supp:pl_data}

Policies are trained for the four tasks in Table~\ref{tab:policy}, \textit{Handle Turning}, \textit{Mixer Opening}, \textit{Mug Flipping}, and \textit{Dish Racking}, and for each of the three robot embodiments. The training executions are successful \method{} retargeting runs. Each provides, per 50\,Hz control frame and hand, the commanded wrist pose and finger targets, the measured wrist pose and finger joints, the pose of each object part, and the robot's contact load on each of the 160 surface regions of the part it touches (Sec.~\ref{supp:pressure}). The contact loads only build the contact references (Sec.~\ref{supp:pl_rewards}), and the policy never observes them.

\subsection{Data Generation}
\label{supp:pl_gen}

As in MimicGen~\cite{mandlekar2023mimicgen}, we generate candidate executions by taking a random training execution and moving its commanded wrist trajectory by a planar rigid transform ($x$, $y$, yaw) to a new object layout. The layout's position is drawn uniformly over the training layouts' range, widened by 10\,cm on each side. Its yaw is uniform over $\pm 180^\circ$, except on \textit{Dish Racking}, where it stays within $\pm 0.3$\,rad of the source execution's yaw and the rack moves rigidly with the plate. The execution's free-space approach is then replaced by a transit from a new start, the wrist poses and finger targets at which the human began another random training demonstration. The transit has minimum-jerk timing and spherical interpolation of the wrist rotation, and passes through a waypoint 8\,cm above the joining pose. It joins the execution's own motion 50 frames (1\,s) before that hand's first contact. Finger targets are interpolated linearly from the new start to the joining frame. We replay 2048 candidates per task and hand in the simulator and keep the ones that pass the task's success rule.

\subsection{Observations and Actions}
\label{supp:pl_obs}

Table~\ref{tab:supp_pl_obs} lists the observations. Every pose is expressed in the frame of the object part the hand acts on, so the observation does not depend on where the object stands. On \textit{Mixer Opening}, the right hand's part is the mixer head and the left hand's the base. On the other tasks, each hand uses the manipulated object. The policy observes neither contact nor time.

An action is, per hand, a wrist target relative to the measured wrist, as a translation and a rotation vector expressed in the part's frame, and absolute finger joint targets ($6 + J$ values, with $J = 1$, 16, and 22 for the Robotiq, Allegro, and Sharpa). A chunk holds $H = 16$ consecutive actions, each relative to the wrist and object poses measured at the frame where the chunk was drawn. The first $R = 8$ actions of a chunk are executed open loop (0.16\,s), and then a new chunk is drawn. Observations are standardized with the training data's mean and standard deviation and clipped to $\pm 10$. Actions are standardized per chunk position and dimension.

\begin{table}[h!]
\centering
\caption{\footnotesize\textbf{Policy observation.} Per hand $s$, everything is expressed in the frame of the object part $O_s$ that the hand acts on. Rotations use the 6-D representation. \textit{Mixer Opening} and \textit{Mug Flipping} observe both hands.}
\label{tab:supp_pl_obs}
\small
\begin{tabular}{@{}llc@{}}
\toprule
Entry & Tasks & Dimensions \\
\midrule
Wrist position and rotation in $O_s$ & all & $3 + 6$ \\
Other hand's wrist position and rotation in $O_s$ & two-hand tasks & $3 + 6$ \\
Finger joint positions & all & $J$ \\
Wrist height above the table & all & 1 \\
Up vector of $O_s$ in its own frame, height of $O_s$ above the table & Dish Racking, Mug Flipping & $3 + 1$ \\
Rack position and rotation in $O_s$ & Dish Racking & $3 + 6$ \\
Task progress since the start (hinge angle or rise of the part) & all & 1 \\
\bottomrule
\end{tabular}
\end{table}

\subsection{Diffusion Policy Behavior Cloning}
\label{supp:pl_bc}

The BC policy is a state-based Diffusion Policy~\cite{chi2023diffusion} that models the distribution of standardized action chunks conditioned on the observation. The denoising network embeds the diffusion timestep sinusoidally (64 dimensions), maps the observation and the timestep embedding through a two-layer MLP to a conditioning vector, and passes the projected noisy chunk through four residual blocks. Each block applies LayerNorm, a FiLM modulation~\cite{perez2018film} by the conditioning vector, and a two-layer SiLU MLP. Table~\ref{tab:supp_pl_bc} lists the training settings. Each training sample consists of an action chunk from a successful retargeted or augmented execution and the corresponding observation at the first frame of the chunk. At inference, an action chunk is sampled through iterative denoising from Gaussian noise. The same architecture and settings are used for every task and robot embodiment.

\begin{table}[h!]
\centering
\caption{\footnotesize\textbf{Behavior cloning settings.} Shared by all tasks and robot embodiments.}
\label{tab:supp_pl_bc}
\small
\begin{tabular}{@{}ll@{}}
\toprule
Setting & Value \\
\midrule
Chunk length $H$, executed actions $R$ & 16, 8 \\
Network & width 1024, 4 FiLM residual blocks \\
Diffusion timestep embedding & 64 dimensions \\
Sampling & iterative denoising from $\mathcal{N}(0,I)$ \\
Optimizer & AdamW, weight decay $10^{-4}$ \\
Learning rate & $3\cdot10^{-4}$, one-cycle schedule with 5\% warm-up \\
Steps, batch size & 80{,}000, 1024 \\
Observation noise & $\mathcal{N}(0,0.05^2)$ on the standardized observation \\
Gradient clipping, weight EMA & norm 1.0, decay 0.999 (the EMA weights are deployed) \\
Validation & 10\% of the source executions held out, grouped by source \\
Training data & successful retargeted and augmented executions \\
\bottomrule
\end{tabular}
\end{table}

\subsection{Policy Guidance for Reinforcement Learning}
\label{supp:pl_rewards}

Both reinforcement learning variants start from the same pretrained Diffusion Policy for each task and robot and differ only in the guidance reward. The simulator provides contact forces for the reward, while the policy observes states only.

\paragraph{Contact references.}
For each task and robot embodiment, we aggregate the normal contact forces recorded during successful retargeted executions over the 160 surface regions of each task-relevant object part $j \in \mathcal{J}$. We construct a binary reference mask $\hat{\mathbf{m}}^j \in \{0,1\}^{R_j}$ by selecting the smallest set of regions that accounts for 80\% of the accumulated contact load. The corresponding reference force $\hat{F}^j$ is the median normal force supported by these regions during contact frames.

\paragraph{Contact guidance.}
At frame $t$, let $\mathbf{f}_t^j \in \mathbb{R}_{\geq 0}^{R_j}$ denote the normal contact forces exerted by the robot on the surface regions of object part $j$. We compute the force applied to the reference regions and its fraction of the total contact force as
\begin{equation}
 F_t^j = \hat{\mathbf{m}}^{j\top}\mathbf{f}_t^j,\qquad
 \eta_t^j = \frac{F_t^j}{\max(\|\mathbf{f}_t^j\|_1,\epsilon)}.
\end{equation}
Following Eq.~\ref{eq:contact-reward}, the contact reward is
\begin{equation}
 r_{\mathrm{con},t} = \sum_{j \in \mathcal{J}}\left[\mathbb{I}[\|\mathbf{f}_t^j\|_1>0](2\eta_t^j-1)+\beta\min\left(\frac{F_t^j}{\hat{F}^j},1\right)\right].
 \label{eq:supp_contact}
\end{equation}
The first term encourages the policy to concentrate contact forces on the reference regions and penalizes contact elsewhere when contact occurs. The second term encourages sufficient normal force on these regions without rewarding forces beyond the reference level. The total reward is $r_t = r_{\mathrm{task},t}+w_{\mathrm{con}}r_{\mathrm{con},t}$, where $r_{\mathrm{task},t}$ measures task progress and completion. The contact reward does not require temporal alignment with a reference trajectory, allowing the policy to adapt the timing and motion of its interactions to different object configurations and physical properties.

\paragraph{Motion guidance.}
The motion-guided variant replaces the contact reward with a motion-tracking reward. Given the reference motion state $\hat{\mathbf{x}}_t$ from a successful retargeted execution and the corresponding executed motion state $\mathbf{x}_t$, the motion reward is
\begin{equation}
 r_{\mathrm{motion},t} = \exp\left(-\frac{\|\hat{\mathbf{x}}_t-\mathbf{x}_t\|_2}{\ell}\right),
 \label{eq:supp_motion}
\end{equation}
where $\ell>0$ controls the tracking tolerance. The reference motion consists of wrist or object trajectories, as described in Sec.~\ref{sec:policy-method}. The total reward is $r_t=r_{\mathrm{task},t}+w_{\mathrm{motion}}r_{\mathrm{motion},t}$.

\subsection{Policy Fine-Tuning}
\label{supp:pl_ppo}

We fine-tune the pretrained Diffusion Policy using Diffusion Policy Policy Optimization (DPPO)~\cite{ren2025dppo}, which applies policy-gradient optimization to the diffusion denoising process. DPPO treats the intermediate denoising transitions as stochastic policy decisions and optimizes their likelihoods using the rewards obtained from executing the resulting action chunks in simulation. 

At each environment decision, the policy generates an action chunk conditioned on the current observation. The first $R=8$ actions are executed in simulation, and the rewards accumulated over these control steps are used to compute returns and advantages. Policy optimization uses a clipped PPO objective~\cite{schulman2017ppo} with generalized advantage estimation~\cite{schulman2016gae}. Table~\ref{tab:supp_pl_ppo} lists the fine-tuning settings.

\begin{table}[h!]
\centering
\caption{\footnotesize\textbf{Policy fine-tuning settings.} Shared by the motion-guided and contact-guided reinforcement learning variants.}
\label{tab:supp_pl_ppo}
\small
\begin{tabular}{@{}ll@{}}
\toprule
Setting & Value \\
\midrule
Policy initialization & pretrained Diffusion Policy \\
Policy optimization & DPPO \\
Iterations, episodes per iteration & 150, 128 \\
Discount, GAE $\lambda$ & 0.99, 0.95 \\
Clip ratio, target KL (early stop) & 0.2, 0.05 \\
Epochs, minibatch size & 5, $\max(256,\text{decisions}/8)$ \\
Optimizer, learning rate & Adam, $3\cdot10^{-4}$ \\
Value loss weight, entropy weight & 0.5, 0 \\
Gradient clipping & norm 1.0 \\
Advantage normalization & per iteration \\
Physics randomization & half of the copies (Sec.~\ref{supp:pl_protocol}) \\
\bottomrule
\end{tabular}
\end{table}

\subsection{CHORD Baseline}
\label{supp:pl_chord}

CHORD~\cite{zhu2026learning} guides reinforcement learning using human object motion and contact wrench references, rather than robot-specific successful-contact regions. We port its released guidance terms and constants from the public implementation\footnote{\url{https://github.com/nvidia-isaac/video_to_data}, \texttt{robotic\_grounding}.} and apply them to the same simulated tasks and robot models. CHORD combines reference object-pose, hand-pose, joint, and contact-wrench guidance, penalizes unintended and missing contacts, and terminates episodes with large reference deviations.

\subsection{Training and Evaluation Conditions} \label{supp:pl_protocol}  
\paragraph{Training conditions.}
Each RL iteration draws fresh object configurations uniformly over the training layouts' range widened by 10\,cm, with yaw sampled as in data generation (Sec.~\ref{supp:pl_gen}). The initial wrist poses and finger targets are sampled from random training demonstrations. To improve robustness to variations in physical properties, each simulator copy undergoes physics randomization with probability 0.5. For randomized copies, we independently sample hinge friction log-uniformly from $[0.05,1]$\,N\,m with probability 0.6 for articulated objects, scale the object contact friction coefficients uniformly by a factor in $[0.4,1]$ with probability 0.5, and scale the object mass and inertia log-uniformly by a factor in $[1,3]$ with probability 0.5. 

\paragraph{Evaluation conditions.}

Policies are evaluated on initial object configurations not seen in training, with perturbed object mass, surface friction, and hinge friction. For each task and robot, BC, CHORD, motion-guided RL, and contact-guided RL share the same initial configurations and physics perturbations. Each episode is judged by the task's success rule (Table~\ref{tab:supp_tasks}), independent of the training reward.

\paragraph{Seeds and statistics.}
We evaluate each method using three independent seeds with 300 trials per seed for each task and robot embodiment. Training, validation, and test seeds are disjoint, and hyperparameters are selected using validation results. For each seed, we compute the success rate as the fraction of evaluation trials satisfying the task success criterion. Table~\ref{tab:policy} reports the mean and sample standard deviation of the success rates across the three seeds. Average success rates across tasks and robot embodiments are computed by weighting each task-embodiment pair equally.
\subsection{Compute}
\label{supp:pl_compute}

All policy learning runs on NVIDIA H100 PCIe GPUs. Behavior cloning takes about 15 minutes after data loading, and a fine-tuning run of 150 iterations takes 9-20\,h.

%% file: floats/tab_supp_tasks.tex
\begin{table*}[h!]
\centering
\caption{\footnotesize\textbf{Tasks in the \method{} dataset.} All 71 tasks by category, with 100 demonstrations each. \emph{2H} is the number of demonstrations in which both hands touch objects for at least 0.5\,s. \emph{O-O} marks tasks with object-object contact. \emph{Success rule} is the condition that judges every demonstration and every retargeting run, shown abbreviated, with the full rule stored with each task.}
\label{tab:supp_tasks}
\scriptsize
\setlength{\tabcolsep}{4pt}
\renewcommand{\arraystretch}{0.92}
\begin{tabular}{@{}p{2.1cm}lccl@{}}
\toprule
Category & Task & 2H & O-O & Success rule \\
\midrule
\multirow{10}{*}{\parbox{2.1cm}{\raggedright Pick \& Place (10)}} & Banana Pickup & 0 &  & Banana lifted $\geq$10\,cm \\
 & Bowl Pickup & 0 &  & Bowl lifted $\geq$10\,cm \\
 & Can Pickup & 0 &  & Soup can lifted $\geq$10\,cm \\
 & Cube Handover & 100 &  & Cube passed to the other hand and held $\geq$8\,cm up \\
 & Cube Pickup & 0 &  & Cube lifted $\geq$10\,cm \\
 & Cylinder Pickup & 0 &  & Cylinder lifted $\geq$10\,cm \\
 & Mug Pickup & 0 &  & Mug lifted $\geq$10\,cm \\
 & Power Drill Pickup & 0 &  & Drill lifted $\geq$10\,cm \\
 & Two-Cube Bimanual Pickup & 100 &  & Both cubes lifted $\geq$10\,cm \\
 & Wide Box Squeeze-Lift & 100 &  & Box lifted $\geq$10\,cm \\
\midrule
\multirow{14}{*}{\parbox{2.1cm}{\raggedright Articulated Objects (14)}} & Box Opening & 8 &  & Lid opened $\geq$90$^\circ$ \\
 & Capsule Lever Lifting & 0 &  & Lever raised $\geq$70\% of its travel \\
 & Handle Turning & 0 &  & Portafilter handle swung $\geq$75\% of its travel \\
 & Handwheel Rotation & 95 &  & Wheel turned $\geq$540$^\circ$ \\
 & Ketchup Cap Opening & 67 &  & Cap flipped open $\geq$90$^\circ$ \\
 & Laptop Opening & 0 &  & Lid opened $\geq$90$^\circ$ \\
 & Microwave Opening & 0 &  & Door opened $\geq$75$^\circ$ \\
 & Mixer Opening & 69 &  & Mixer head tilted up $\geq$90$^\circ$ \\
 & Notebook Opening & 6 &  & Cover opened $\geq$90$^\circ$ \\
 & Recessed Drawer Pull & 1 &  & Drawer pulled out $\geq$50\% of its travel \\
 & Stapler Press & 3 &  & Stapler pressed $\geq$90\% of the way closed \\
 & Timer Dial Setting & 100 & \cmark & Dial turned $\geq$180$^\circ$ clockwise, timer kept in place \\
 & Toolbox Unlatch-Open & 24 &  & Latch flipped $\geq$30$^\circ$, then lid opened $\geq$45$^\circ$ \\
 & Waffle Iron Opening & 64 &  & Lid opened $\geq$90$^\circ$ \\
\midrule
\multirow{18}{*}{\parbox{2.1cm}{\raggedright Insertion \& Fitting (18)}} & Battery Insertion & 55 & \cmark & Battery seated in the holder against the spring, $\leq$3\,mm off axis \\
 & Book Shelving & 55 & \cmark & Book pushed down into the gap, resting on the shelf \\
 & Charger Plugging & 42 & \cmark & Charger inserted in the socket, $\leq$3\,mm off axis \\
 & Collar Peg Insertion & 100 & \cmark & Peg through the collar, $\geq$5\,cm engaged \\
 & Dish Racking & 1 & \cmark & Plate standing in a rack slot \\
 & Duplo Stacking & 16 & \cmark & Red brick pressed onto the yellow one, $\leq$2\,mm off axis \\
 & Ethernet Plugging & 64 & \cmark & RJ45 plug inserted in the jack, $\leq$3\,mm off axis \\
 & Gear Meshing & 1 & \cmark & Middle gear seated on its shaft, $\leq$2.7\,mm off axis \\
 & Mug Hanging & 0 & \cmark & Mug handle hanging on the front peg \\
 & Pen Capping & 100 & \cmark & Cap pushed onto the marker, $\leq$1.5\,mm off axis \\
 & Pipe Push-Fit & 80 & \cmark & Pipe pushed into the coupling past the ring, $\leq$4\,mm off axis \\
 & Power Plug Insertion & 24 & \cmark & Plug inserted in the outlet, $\leq$3\,mm off axis \\
 & Precision Peg Insertion & 0 & \cmark & Plug seated in the socket, $\leq$1.5\,mm off axis \\
 & Rectangular Peg Insertion & 20 & \cmark & Peg seated in the slot, $\leq$4\,mm off axis \\
 & Round Peg Insertion & 0 & \cmark & Peg inserted in the hole, $\leq$6\,mm off axis \\
 & Side Peg Insertion & 36 & \cmark & Peg inserted sideways into the block, $\leq$4\,mm off axis \\
 & Square Peg Insertion & 18 & \cmark & Peg engaged $\geq$5\,cm in the socket \\
 & USB Insertion & 19 & \cmark & USB stick inserted in the port, $\leq$2\,mm off axis \\
\midrule
\multirow{11}{*}{\parbox{2.1cm}{\raggedright Screwing \& Assembly (11)}} & Bottle Cap Tightening & 100 & \cmark & Cap threaded $\geq$0.75 turns onto the bottle \\
 & Bottle Uncapping & 100 & \cmark & Cap $\geq$2\,cm off the bottle \\
 & Cabinet Assembly & 100 & \cmark & Both doors on their hinge pins and the top screwed on \\
 & Chair Assembly & 87 & \cmark & 2 legs screwed in and the back in place \\
 & Child-Proof Cap Opening & 100 & \cmark & Cap $\geq$2\,cm off the bottle \\
 & Drawer Assembly & 93 & \cmark & 2 trays slid into the box \\
 & Lamp Assembly & 47 & \cmark & Bulb screwed into the base and the shade on the bulb \\
 & Nut Threading & 100 & \cmark & Nut threaded $\geq$3 turns onto the bolt \\
 & Round Table Assembly & 3 & \cmark & Leg screwed into the top and the base onto the leg \\
 & Stool Assembly & 43 & \cmark & All 3 legs screwed into the seat \\
 & Table Leg Assembly & 1 & \cmark & Leg screwed into a corner hole, $\leq$20$^\circ$ tilt \\
\midrule
\multirow{9}{*}{\parbox{2.1cm}{\raggedright Tool Use (9)}} & Ball Pouring & 2 & \cmark & All 5 balls inside the bowl \\
 & Hook Pull & 0 & \cmark & Cube pulled $\geq$15\,cm, resting on the table \\
 & Lid Prying & 23 & \cmark & Lid pried open $\geq$80\% of its travel with the screwdriver touching it \\
 & Nail Hammering & 75 & \cmark & Nail driven $\geq$30\% of its travel by hammer strikes ($\geq$0.3\,m/s) \\
 & Nail Pull then Drive & 100 & \cmark & Red nail pulled out, then grey nail driven $\geq$30\% of its travel \\
 & Padlock Key Turn & 19 & \cmark & Shackle opened $\geq$50\% of its travel \\
 & Spoon Scooping & 100 & \cmark & Ball inside the cup \\
 & Stick Push & 1 & \cmark & Cube within 2\,cm of the tunnel's green end \\
 & Wrench Tightening & 14 & \cmark & Nut turned $\geq$0.25 turn along the thread \\
\midrule
\multirow{5}{*}{\parbox{2.1cm}{\raggedright In-Hand Reorientation (5)}} & Cube Reorientation & 0 &  & Red face up within 25$^\circ$, cube resting \\
 & Mug Flipping & 91 &  & Mug upright within 15$^\circ$, resting on the table \\
 & Peg Uprighting & 21 &  & Peg upright within 10$^\circ$, blue end up, on the table \\
 & Scissors Open-Close & 22 &  & Opened $\geq$40$^\circ$, then closed to $\leq$5$^\circ$ \\
 & Two-Cube One-Hand Pickup & 0 & \cmark & Both cubes $\geq$10\,cm up, touched by 1 hand \\
\midrule
\multirow{4}{*}{\parbox{2.1cm}{\raggedright Non-Prehensile (4)}} & Box Pivoting & 69 & \cmark & Box standing on its end at the ledge, never carried ($\leq$1.2\,cm off the table) \\
 & Card Slide and Pick & 0 & \cmark & Card lifted $\geq$10\,cm \\
 & Crate Walking & 53 &  & Crate moved $\geq$15\,cm, standing on its base \\
 & T Pushing & 24 &  & T within 15\,mm and 10$^\circ$ of the goal outline \\
\bottomrule
\end{tabular}
\end{table*}

%% file: arxiv.bbl
\begin{thebibliography}{71}
\providecommand{\natexlab}[1]{#1}
\providecommand{\url}[1]{\texttt{#1}}
\expandafter\ifx\csname urlstyle\endcsname\relax
  \providecommand{\doi}[1]{doi: #1}\else
  \providecommand{\doi}{doi: \begingroup \urlstyle{rm}\Url}\fi

\bibitem[Ankile et~al.(2024)Ankile, Simeonov, Shenfeld, Torne, and
  Agrawal]{ankile2024resip}
Lars Ankile, Anthony Simeonov, Idan Shenfeld, Marcel Torne, and Pulkit Agrawal.
\newblock From imitation to refinement -- residual rl for precise assembly,
  2024.

\bibitem[Antotsiou et~al.(2018)Antotsiou, Garcia-Hernando, and
  Kim]{antotsiou2018task}
Dafni Antotsiou, Guillermo Garcia-Hernando, and Tae-Kyun Kim.
\newblock Task-oriented hand motion retargeting for dexterous manipulation
  imitation.
\newblock In \emph{European Conference on Computer Vision}, pages 287--301.
  Springer, 2018.

\bibitem[Argall et~al.(2009)Argall, Chernova, Veloso, and
  Browning]{argall2009survey}
Brenna~D. Argall, Sonia Chernova, Manuela Veloso, and Brett Browning.
\newblock A survey of robot learning from demonstration.
\newblock \emph{Robotics and Autonomous Systems}, 57\penalty0 (5):\penalty0
  469--483, 2009.

\bibitem[Atkeson and Schaal(1997)]{atkeson1997robot}
Christopher~G. Atkeson and Stefan Schaal.
\newblock Robot learning from demonstration.
\newblock In \emph{Machine Learning: Proceedings of the Fourteenth
  International Conference (ICML '97)}, pages 12--20. Morgan Kaufmann, 1997.

\bibitem[Banerjee et~al.(2025)Banerjee, Shkodrani, Moulon, Hampali, Han, Zhang,
  Zhang, Fountain, Miller, Basol, Newcombe, Wang, Engel, and
  Hodan]{banerjee2025hot3d}
Prithviraj Banerjee, Sindi Shkodrani, Pierre Moulon, Shreyas Hampali, Shangchen
  Han, Fan Zhang, Linguang Zhang, Jade Fountain, Edward Miller, Selen Basol,
  Richard Newcombe, Robert Wang, Jakob~Julian Engel, and Tomas Hodan.
\newblock {HOT3D}: Hand and object tracking in {3D} from egocentric multi-view
  videos.
\newblock In \emph{IEEE/CVF Conference on Computer Vision and Pattern
  Recognition (CVPR)}, 2025.

\bibitem[Billard et~al.(2008)Billard, Calinon, Dillmann, and
  Schaal]{billard2008robot}
Aude Billard, Sylvain Calinon, R{\"u}diger Dillmann, and Stefan Schaal.
\newblock Robot programming by demonstration.
\newblock In \emph{Springer Handbook of Robotics}, pages 1371--1394. Springer,
  2008.

\bibitem[Brahmbhatt et~al.(2019)Brahmbhatt, Ham, Kemp, and
  Hays]{brahmbhatt2019contactdb}
Samarth Brahmbhatt, Cusuh Ham, Charles~C Kemp, and James Hays.
\newblock Contactdb: Analyzing and predicting grasp contact via thermal
  imaging.
\newblock In \emph{2019 IEEE/CVF Conference on Computer Vision and Pattern
  Recognition (CVPR)}, pages 8701--8711. IEEE, 2019.

\bibitem[Brahmbhatt et~al.(2020)Brahmbhatt, Tang, Twigg, Kemp, and
  Hays]{brahmbhatt2020contactpose}
Samarth Brahmbhatt, Chengcheng Tang, Christopher~D Twigg, Charles~C Kemp, and
  James Hays.
\newblock Contactpose: A dataset of grasps with object contact and hand pose.
\newblock In \emph{European Conference on Computer Vision}, pages 361--378.
  Springer, 2020.

\bibitem[Calli et~al.(2015)Calli, Walsman, Singh, Srinivasa, Abbeel, and
  Dollar]{calli2015ycb}
Berk Calli, Aaron Walsman, Arjun Singh, Siddhartha Srinivasa, Pieter Abbeel,
  and Aaron~M. Dollar.
\newblock Benchmarking in manipulation research: Using the {Yale-CMU-Berkeley}
  object and model set.
\newblock \emph{IEEE Robotics \& Automation Magazine}, 22\penalty0
  (3):\penalty0 36--52, 2015.

\bibitem[Chao et~al.(2021)Chao, Yang, Xiang, Molchanov, Handa, Tremblay,
  Narang, Van~Wyk, Iqbal, Birchfield, et~al.]{chao2021dexycb}
Yu-Wei Chao, Wei Yang, Yu Xiang, Pavlo Molchanov, Ankur Handa, Jonathan
  Tremblay, Yashraj~S Narang, Karl Van~Wyk, Umar Iqbal, Stan Birchfield, et~al.
\newblock Dexycb: A benchmark for capturing hand grasping of objects.
\newblock In \emph{2021 IEEE/CVF Conference on Computer Vision and Pattern
  Recognition (CVPR)}, pages 9040--9049. IEEE, 2021.

\bibitem[Chen et~al.(2024)Chen, Wang, Yang, and Liu]{chen2024objdex}
Yuanpei Chen, Chen Wang, Yaodong Yang, and C~Karen Liu.
\newblock Object-centric dexterous manipulation from human motion data.
\newblock \emph{arXiv preprint arXiv:2411.04005}, 2024.

\bibitem[Chi et~al.(2023)Chi, Feng, Du, Xu, Cousineau, Burchfiel, and
  Song]{chi2023diffusion}
Cheng Chi, Siyuan Feng, Yilun Du, Zhenjia Xu, Eric Cousineau, Benjamin
  Burchfiel, and Shuran Song.
\newblock Diffusion policy: Visuomotor policy learning via action diffusion.
\newblock In \emph{Robotics: Science and Systems (RSS)}, 2023.

\bibitem[Cho et~al.(2024)Cho, Lee, Yi, Kim, Woo, Kim, Ha, Lee, Ryu, Woo, and
  Kim]{cho2024hograspnet}
Woojin Cho, Jihyun Lee, Minjae Yi, Minje Kim, Taeyun Woo, Donghwan Kim, Taewook
  Ha, Hyokeun Lee, Je-Hwan Ryu, Woontack Woo, and Tae-Kyun Kim.
\newblock Dense hand-object(ho) graspnet with full grasping taxonomy and
  dynamics.
\newblock In \emph{ECCV}, 2024.

\bibitem[Choi et~al.(2026)Choi, Oh, and Lim]{choi2026graspandlift}
Byeonggyeol Choi, Woojin Oh, and Jongwoo Lim.
\newblock Grasp-and-lift: Executable 3d hand-object interaction reconstruction
  via physics-in-the-loop optimization.
\newblock \emph{arXiv preprint arXiv:2601.18121}, 2026.

\bibitem[Dai et~al.(2026)Dai, He, Hogan, Pan, Fu, Hsieh, Liu, Malik, Shi, and
  Sharma]{dai2026card}
Cunxi Dai, Botao He, Francois~R. Hogan, Wei Pan, Rao Fu, Wen-Han Hsieh, Ruoshi
  Liu, Jitendra Malik, Guanya Shi, and Akash Sharma.
\newblock {CARD}: Contact-anchored retargeting for dexterous manipulation,
  2026.

\bibitem[Dasari et~al.(2023)Dasari, Gupta, and Kumar]{dasari2023pgdm}
Sudeep Dasari, Abhinav Gupta, and Vikash Kumar.
\newblock Learning dexterous manipulation from exemplar object trajectories and
  pre-grasps.
\newblock In \emph{2023 IEEE international conference on robotics and
  automation (ICRA)}, pages 3889--3896. IEEE, 2023.

\bibitem[Dong et~al.(2026)Dong, Johnson-Roberson, and Zhi]{dong2026}
Xiaoxiang Dong, Matthew Johnson-Roberson, and Weiming Zhi.
\newblock Joint flow trajectory optimization for feasible robot motion
  generation from video demonstrations.
\newblock In \emph{2026 IEEE International Conference on Robotics and
  Automation (ICRA)}, pages 1346--1353, 2026.

\bibitem[Elandt et~al.(2019)Elandt, Drumwright, Sherman, and
  Ruina]{elandt2019pressure}
Ryan Elandt, Evan Drumwright, Michael Sherman, and Andy Ruina.
\newblock A pressure field model for fast, robust approximation of net contact
  force and moment between nominally rigid objects.
\newblock In \emph{2019 IEEE/RSJ International Conference on Intelligent Robots
  and Systems (IROS)}, pages 8238--8245, 2019.

\bibitem[Fan et~al.(2023)Fan, Taheri, Tzionas, Kocabas, Kaufmann, Black, and
  Hilliges]{fan2023arctic}
Zicong Fan, Omid Taheri, Dimitrios Tzionas, Muhammed Kocabas, Manuel Kaufmann,
  Michael~J Black, and Otmar Hilliges.
\newblock Arctic: A dataset for dexterous bimanual hand-object manipulation.
\newblock In \emph{2023 IEEE/CVF Conference on Computer Vision and Pattern
  Recognition (CVPR)}, pages 12943--12954. IEEE, 2023.

\bibitem[Feng et~al.(2026)Feng, Leung, Wang, Yang, Qi, and
  Culbertson]{feng2026regrind}
Yunhai Feng, Natalie Leung, Jiaxuan Wang, Lujie Yang, Haozhi Qi, and Preston
  Culbertson.
\newblock A minimalist retargeting-guided reinforcement learning recipe for
  dexterous manipulation, 2026.

\bibitem[Fu et~al.(2025)Fu, Zhang, Jiang, Fu, Funk, Ritchie, and
  Sridhar]{fu2025gigahands}
Rao Fu, Dingxi Zhang, Alex Jiang, Wanjia Fu, Austin Funk, Daniel Ritchie, and
  Srinath Sridhar.
\newblock Gigahands: A massive annotated dataset of bimanual hand activities.
\newblock In \emph{2025 IEEE/CVF Conference on Computer Vision and Pattern
  Recognition (CVPR)}, pages 17461--17474. IEEE, 2025.

\bibitem[Grady et~al.(2022)Grady, Tang, Brahmbhatt, Twigg, Wan, Hays, and
  Kemp]{grady2022pressurevision}
Patrick Grady, Chengcheng Tang, Samarth Brahmbhatt, Christopher~D Twigg,
  Chengde Wan, James Hays, and Charles~C Kemp.
\newblock Pressurevision: estimating hand pressure from a single rgb image.
\newblock In \emph{European Conference on Computer Vision}, pages 328--345.
  Springer, 2022.

\bibitem[Handa et~al.(2020)Handa, Van~Wyk, Yang, Liang, Chao, Wan, Birchfield,
  Ratliff, and Fox]{handa2020dexpilot}
Ankur Handa, Karl Van~Wyk, Wei Yang, Jacky Liang, Yu-Wei Chao, Qian Wan, Stan
  Birchfield, Nathan Ratliff, and Dieter Fox.
\newblock Dexpilot: Vision-based teleoperation of dexterous robotic hand-arm
  system.
\newblock In \emph{2020 IEEE international conference on robotics and
  automation (ICRA)}, pages 9164--9170. IEEE, 2020.

\bibitem[Heo et~al.(2023)Heo, Lee, Lee, and Lim]{heo2023furniturebench}
Minho Heo, Youngwoon Lee, Doohyun Lee, and Joseph~J. Lim.
\newblock {FurnitureBench}: Reproducible real-world benchmark for long-horizon
  complex manipulation.
\newblock In \emph{Proceedings of Robotics: Science and Systems}, Daegu,
  Republic of Korea, 2023.

\bibitem[Hoque et~al.(2026)Hoque, Huang, Yoon, Zhang, et~al.]{hoque2026egodex}
Ryan Hoque, Peide Huang, David Yoon, Jian Zhang, et~al.
\newblock Egodex: Learning dexterous manipulation from large-scale egocentric
  video.
\newblock In \emph{International Conference on Learning Representations}, pages
  4218--4237, 2026.

\bibitem[Hsieh et~al.(2025)Hsieh, Tu, Hung, and Ke]{hsieh2025dexman}
Jhen Hsieh, Kuan-Hsun Tu, Kuo-Han Hung, and Tsung-Wei Ke.
\newblock Dexman: Learning bimanual dexterous manipulation from human and
  generated videos, 2025.

\bibitem[Jiang et~al.(2025)Jiang, Xie, Lin, Xu, Wan, Mandlekar, Fan, and
  Zhu]{jiang2025dexmimicgen}
Zhenyu Jiang, Yuqi Xie, Kevin Lin, Zhenjia Xu, Weikang Wan, Ajay Mandlekar,
  Linxi Fan, and Yuke Zhu.
\newblock Dexmimicgen: Automated data generation for bimanual dexterous
  manipulation via imitation learning.
\newblock In \emph{2025 IEEE International Conference on Robotics and
  Automation (ICRA)}, 2025.

\bibitem[Kumar and Todorov(2015)]{kumar2015haptix}
Vikash Kumar and Emanuel Todorov.
\newblock Mujoco haptix: A virtual reality system for hand manipulation.
\newblock In \emph{2015 IEEE-RAS 15th International Conference on Humanoid
  Robots (Humanoids)}, pages 657--663, 2015.

\bibitem[Kwon et~al.(2021)Kwon, Tekin, St{\"u}hmer, Bogo, and
  Pollefeys]{kwon2021h2o}
Taein Kwon, Bugra Tekin, Jan St{\"u}hmer, Federica Bogo, and Marc Pollefeys.
\newblock {H2O}: Two hands manipulating objects for first person interaction
  recognition.
\newblock In \emph{IEEE/CVF International Conference on Computer Vision
  (ICCV)}, 2021.

\bibitem[Lakshmipathy et~al.(2025)Lakshmipathy, Hodgins, and
  Pollard]{lakshmipathy2025kinematic}
Arjun~S Lakshmipathy, Jessica~K Hodgins, and Nancy~S Pollard.
\newblock Kinematic motion retargeting for contact-rich anthropomorphic
  manipulations.
\newblock \emph{ACM Transactions on Graphics}, 44\penalty0 (2):\penalty0 1--20,
  2025.

\bibitem[Li et~al.(2025)Li, Li, Liu, Li, and Huang]{li2025maniptrans}
Kailin Li, Puhao Li, Tengyu Liu, Yuyang Li, and Siyuan Huang.
\newblock Maniptrans: Efficient dexterous bimanual manipulation transfer via
  residual learning.
\newblock In \emph{2025 IEEE/CVF Conference on Computer Vision and Pattern
  Recognition (CVPR)}, pages 6991--7003. IEEE, 2025.

\bibitem[Liu et~al.(2024{\natexlab{a}})Liu, Lyu, Zhang, Du, and
  Yi]{liu2024quasisim}
Xueyi Liu, Kangbo Lyu, Jieqiong Zhang, Tao Du, and Li Yi.
\newblock Parameterized quasi-physical simulators for dexterous manipulations
  transfer.
\newblock In \emph{European Conference on Computer Vision}, pages 164--182.
  Springer, 2024{\natexlab{a}}.

\bibitem[Liu et~al.(2025)Liu, Adalibieke, Han, Qin, and Yi]{liu2025dextrack}
Xueyi Liu, Jianibieke Adalibieke, Qianwei Han, Yuzhe Qin, and Li Yi.
\newblock Dextrack: Towards generalizable neural tracking control for dexterous
  manipulation from human references.
\newblock In \emph{International Conference on Learning Representations}, pages
  85970--85994, 2025.

\bibitem[Liu et~al.(2024{\natexlab{b}})Liu, Yang, Si, Liu, Li, Zhang, Liu, and
  Yi]{liu2024taco}
Yun Liu, Haolin Yang, Xu Si, Ling Liu, Zipeng Li, Yuxiang Zhang, Yebin Liu, and
  Li Yi.
\newblock {TACO}: Benchmarking generalizable bimanual tool-action-object
  understanding.
\newblock In \emph{IEEE/CVF Conference on Computer Vision and Pattern
  Recognition (CVPR)}, 2024{\natexlab{b}}.

\bibitem[Lum et~al.(2025)Lum, Lee, Liu, and Bohg]{lum2025crossing}
Tyler Ga~Wei Lum, Olivia~Y Lee, C~Karen Liu, and Jeannette Bohg.
\newblock Crossing the human-robot embodiment gap with sim-to-real rl using one
  human demonstration.
\newblock \emph{arXiv preprint arXiv:2504.12609}, 2025.

\bibitem[Mandi et~al.(2025)Mandi, Hou, Fox, Narang, Mandlekar, and
  Song]{mandi2025dexmachina}
Zhao Mandi, Yifan Hou, Dieter Fox, Yashraj Narang, Ajay Mandlekar, and Shuran
  Song.
\newblock Dexmachina: Functional retargeting for bimanual dexterous
  manipulation.
\newblock \emph{arXiv preprint arXiv:2505.24853}, 2025.

\bibitem[Mandlekar et~al.(2023)Mandlekar, Nasiriany, Wen, Akinola, Narang, Fan,
  Zhu, and Fox]{mandlekar2023mimicgen}
Ajay Mandlekar, Soroush Nasiriany, Bowen Wen, Iretiayo Akinola, Yashraj Narang,
  Linxi Fan, Yuke Zhu, and Dieter Fox.
\newblock {MimicGen}: A data generation system for scalable robot learning
  using human demonstrations.
\newblock In \emph{Conference on Robot Learning (CoRL)}, 2023.

\bibitem[Mittal et~al.(2025)Mittal, Roth, Tigue, Richard, Zhang, Du,
  Serrano-Munoz, Yao, Zurbr{\"u}gg, Rudin, et~al.]{mittal2025isaac}
Mayank Mittal, Pascal Roth, James Tigue, Antoine Richard, Octi Zhang, Peter Du,
  Antonio Serrano-Munoz, Xinjie Yao, Ren{\'e} Zurbr{\"u}gg, Nikita Rudin,
  et~al.
\newblock Isaac lab: A gpu-accelerated simulation framework for multi-modal
  robot learning.
\newblock \emph{arXiv preprint arXiv:2511.04831}, 2025.

\bibitem[Narang et~al.(2022)Narang, Storey, Akinola, Macklin, Reist,
  Wawrzyniak, Guo, Moravanszky, State, Lu, Handa, and Fox]{narang2022factory}
Yashraj Narang, Kier Storey, Iretiayo Akinola, Miles Macklin, Philipp Reist,
  Lukasz Wawrzyniak, Yunrong Guo, Adam Moravanszky, Gavriel State, Michelle Lu,
  Ankur Handa, and Dieter Fox.
\newblock Factory: Fast contact for robotic assembly.
\newblock In \emph{Proceedings of Robotics: Science and Systems}, New York
  City, NY, USA, 2022.

\bibitem[Ni et~al.(2026)Ni, Zhang, Wei, Chen, Zhang, Shi, and
  Wang]{ni2026tactidex}
Suting Ni, Hanbing Zhang, Zhenyu Wei, Guo Chen, Chixuan Zhang, Ye Shi, and
  Jingya Wang.
\newblock Tactidex: A real-world tactile-guided benchmark for human-like
  dexterous manipulation.
\newblock \emph{arXiv preprint arXiv:2607.09190}, 2026.

\bibitem[Orbik et~al.(2021)Orbik, Li, and Lee]{orbik2021retargeting}
Jedrzej Orbik, Shile Li, and Dongheui Lee.
\newblock Human hand motion retargeting for dexterous robotic hand.
\newblock In \emph{2021 18th International Conference on Ubiquitous Robots
  (UR)}, pages 264--270, 2021.

\bibitem[Pan et~al.(2025)Pan, Wang, Qi, Urain, Liu, Bharadhwaj, Sharma, Wu,
  Shi, Malik, et~al.]{pan2025spider}
Chaoyi Pan, Changhao Wang, Haozhi Qi, Julen Urain, Zixi Liu, Homanga
  Bharadhwaj, Akash Sharma, Tingfan Wu, Guanya Shi, Jitendra Malik, et~al.
\newblock Spider: Scalable physics-informed dexterous retargeting.
\newblock \emph{arXiv preprint arXiv:2511.09484}, 2025.

\bibitem[Park et~al.(2025)Park, Lee, Choi, Lee, Kim, Kim, and
  Joo]{park2025learning}
Sungjae Park, Seungho Lee, Mingi Choi, Jiye Lee, Jeonghwan Kim, Jisoo Kim, and
  Hanbyul Joo.
\newblock Learning to transfer human hand skills for robot manipulations.
\newblock \emph{arXiv preprint arXiv:2501.04169}, 2025.

\bibitem[Perez et~al.(2018)Perez, Strub, de~Vries, Dumoulin, and
  Courville]{perez2018film}
Ethan Perez, Florian Strub, Harm de Vries, Vincent Dumoulin, and Aaron
  Courville.
\newblock {FiLM}: Visual reasoning with a general conditioning layer.
\newblock In \emph{AAAI Conference on Artificial Intelligence}, 2018.

\bibitem[Qin et~al.(2022)Qin, Wu, Liu, Jiang, Yang, Fu, and Wang]{qin2022dexmv}
Yuzhe Qin, Yueh-Hua Wu, Shaowei Liu, Hanwen Jiang, Ruihan Yang, Yang Fu, and
  Xiaolong Wang.
\newblock Dexmv: Imitation learning for dexterous manipulation from human
  videos.
\newblock In \emph{European Conference on Computer Vision}, pages 570--587.
  Springer, 2022.

\bibitem[Qin et~al.(2023)Qin, Yang, Huang, Van~Wyk, Su, Wang, Chao, and
  Fox]{qin2023anyteleop}
Yuzhe Qin, Wei Yang, Binghao Huang, Karl Van~Wyk, Hao Su, Xiaolong Wang, Yu-Wei
  Chao, and Dieter Fox.
\newblock Anyteleop: A general vision-based dexterous robot arm-hand
  teleoperation system.
\newblock \emph{arXiv preprint arXiv:2307.04577}, 2023.

\bibitem[Rajeswaran et~al.(2017)Rajeswaran, Kumar, Gupta, Vezzani, Schulman,
  Todorov, and Levine]{rajeswaran2017learning}
Aravind Rajeswaran, Vikash Kumar, Abhishek Gupta, Giulia Vezzani, John
  Schulman, Emanuel Todorov, and Sergey Levine.
\newblock Learning complex dexterous manipulation with deep reinforcement
  learning and demonstrations.
\newblock \emph{arXiv preprint arXiv:1709.10087}, 2017.

\bibitem[Ren et~al.(2025)Ren, Lidard, Ankile, Simeonov, Agrawal, Majumdar,
  Burchfiel, Dai, and Simchowitz]{ren2025dppo}
Allen~Z. Ren, Justin Lidard, Lars~L. Ankile, Anthony Simeonov, Pulkit Agrawal,
  Anirudha Majumdar, Benjamin Burchfiel, Hongkai Dai, and Max Simchowitz.
\newblock Diffusion policy policy optimization.
\newblock In \emph{International Conference on Learning Representations
  (ICLR)}, 2025.

\bibitem[Ren et~al.(2026)Ren, Jiang, Yang, Jia, Jiang, Li, Yao, Lin, Shen,
  Bing, Long, and Cao]{ren2026c2dex}
Jie Ren, Zhehao Jiang, Yinhong Yang, Haorui Jia, Han Jiang, Ben Li, Yao Yao,
  Cheng Lin, Qiu Shen, Zhenshan Bing, Xiao-Xiao Long, and Xun Cao.
\newblock C2dex: Contact-consistent reconstruction and retargeting for
  dexterous manipulation from monocular video, 2026.

\bibitem[Romero et~al.(2017)Romero, Tzionas, and Black]{MANO2017}
Javier Romero, Dimitrios Tzionas, and Michael~J. Black.
\newblock Embodied hands: Modeling and capturing hands and bodies together.
\newblock \emph{ACM Transactions on Graphics, (Proc. SIGGRAPH Asia)},
  36\penalty0 (6):\penalty0 1--17, 2017.

\bibitem[Schulman et~al.(2016)Schulman, Moritz, Levine, Jordan, and
  Abbeel]{schulman2016gae}
John Schulman, Philipp Moritz, Sergey Levine, Michael Jordan, and Pieter
  Abbeel.
\newblock High-dimensional continuous control using generalized advantage
  estimation.
\newblock In \emph{International Conference on Learning Representations
  (ICLR)}, 2016.

\bibitem[Schulman et~al.(2017)Schulman, Wolski, Dhariwal, Radford, and
  Klimov]{schulman2017ppo}
John Schulman, Filip Wolski, Prafulla Dhariwal, Alec Radford, and Oleg Klimov.
\newblock Proximal policy optimization algorithms.
\newblock \emph{arXiv preprint arXiv:1707.06347}, 2017.

\bibitem[Song et~al.(2025)Song, Li, Fu, Murphy, Zhou, Shiv, Li, Xiong, Owens,
  Du, et~al.]{song2025opentouch}
Yuxin~Ray Song, Jinzhou Li, Rao Fu, Devin Murphy, Kaichen Zhou, Rishi Shiv,
  Yaqi Li, Haoyu Xiong, Crystal~Elaine Owens, Yilun Du, et~al.
\newblock Opentouch: Bringing full-hand touch to real-world interaction.
\newblock \emph{arXiv preprint arXiv:2512.16842}, 2025.

\bibitem[Sundaram et~al.(2019)Sundaram, Kellnhofer, Li, Zhu, Torralba, and
  Matusik]{sundaram2019stag}
Subramanian Sundaram, Petr Kellnhofer, Yunzhu Li, Jun-Yan Zhu, Antonio
  Torralba, and Wojciech Matusik.
\newblock Learning the signatures of the human grasp using a scalable tactile
  glove.
\newblock \emph{Nature}, 569\penalty0 (7758), 2019.

\bibitem[Taheri et~al.(2020)Taheri, Ghorbani, Black, and
  Tzionas]{taheri2020grab}
Omid Taheri, Nima Ghorbani, Michael~J Black, and Dimitrios Tzionas.
\newblock Grab: A dataset of whole-body human grasping of objects.
\newblock In \emph{European conference on computer vision}, pages 581--600.
  Springer, 2020.

\bibitem[Tang et~al.(2024)Tang, Akinola, Xu, Wen, Handa, Wyk, Fox, Sukhatme,
  Ramos, and Narang]{tang2024automate}
Bingjie Tang, Iretiayo Akinola, Jie Xu, Bowen Wen, Ankur Handa, Karl~Van Wyk,
  Dieter Fox, Gaurav~S. Sukhatme, Fabio Ramos, and Yashraj Narang.
\newblock {AutoMate}: Specialist and generalist assembly policies over diverse
  geometries.
\newblock In \emph{Proceedings of Robotics: Science and Systems}, Delft,
  Netherlands, 2024.

\bibitem[Wagenmaker et~al.(2025)Wagenmaker, Nakamoto, Zhang, Park, Yagoub,
  Nagabandi, Gupta, and Levine]{wagenmaker2025dsrl}
Andrew Wagenmaker, Mitsuhiko Nakamoto, Yunchu Zhang, Seohong Park, Waleed
  Yagoub, Anusha Nagabandi, Abhishek Gupta, and Sergey Levine.
\newblock Steering your diffusion policy with latent space reinforcement
  learning, 2025.

\bibitem[Wang et~al.(2024)Wang, Shi, Wang, Zhang, Fei-Fei, and
  Liu]{wang2024dexcap}
Chen Wang, Haochen Shi, Weizhuo Wang, Ruohan Zhang, Li Fei-Fei, and C.~Karen
  Liu.
\newblock {DexCap}: Scalable and portable mocap data collection system for
  dexterous manipulation.
\newblock In \emph{Proceedings of Robotics: Science and Systems}, Delft,
  Netherlands, 2024.

\bibitem[Williams et~al.(2017)Williams, Drews, Goldfain, Rehg, and
  Theodorou]{williams2017mppi}
Grady Williams, Paul Drews, Brian Goldfain, James~M. Rehg, and Evangelos~A.
  Theodorou.
\newblock Information theoretic model predictive control: Theory and
  applications to autonomous driving, 2017.

\bibitem[Wu et~al.(2026{\natexlab{a}})Wu, Yao, He, Liu, Zeng, Jiang, Yang,
  Zhang, and Zhao]{wu2026toporetarget}
Jielin Wu, Shenzhe Yao, Guanqi He, Xiaohan Liu, Zhaoqing Zeng, Xiangrui Jiang,
  Han Yang, Wentao Zhang, and Hang Zhao.
\newblock Toporetarget: Interaction-preserving retargeting for dexterous
  manipulation.
\newblock \emph{arXiv preprint arXiv:2606.16272}, 2026{\natexlab{a}}.

\bibitem[Wu et~al.(2026{\natexlab{b}})Wu, Zeng, Jing, Ye, and
  Wang]{wu2026reforce}
Yuhang Wu, Lingqi Zeng, Changwei Jing, Jianglong Ye, and Xiaolong Wang.
\newblock Reforce: Learning force-aware retargeting for dexterous manipulation,
  2026{\natexlab{b}}.

\bibitem[Xu et~al.(2025{\natexlab{a}})Xu, Zhang, Hou, Xu, Fan, Veloso, and
  Song]{xu2025dexumi}
Mengda Xu, Han Zhang, Yifan Hou, Zhenjia Xu, Linxi Fan, Manuela Veloso, and
  Shuran Song.
\newblock Dexumi: Using human hand as the universal manipulation interface for
  dexterous manipulation.
\newblock \emph{arXiv preprint arXiv:2505.21864}, 2025{\natexlab{a}}.

\bibitem[Xu et~al.(2025{\natexlab{b}})Xu, Sun, Chen, Ma, Sun, Zhao, Yuan, Yi,
  Zhu, Lu, et~al.]{xu2025dexcanvas}
Xinyue Xu, Jieqiang Sun, Siyuan Chen, Lanjie Ma, Ke Sun, Bin Zhao, Jianbo Yuan,
  Sheng Yi, Haohua Zhu, Irvine Lu, et~al.
\newblock Dexcanvas: Bridging human demonstrations and robot learning for
  dexterous manipulation.
\newblock \emph{arXiv preprint arXiv:2510.15786}, 2025{\natexlab{b}}.

\bibitem[Yang et~al.(2026)Yang, Liu, Zhou, Lv, Cui, Yi, Zhu, Lu, and
  Sun]{yang2026contactanchored}
Zihao Yang, Chengyuan Liu, Yu Zhou, Runze Lv, Tianyu Cui, Sheng Yi, Haohua Zhu,
  Irvine Lu, and JieQ Sun.
\newblock Dexterous robot manipulation from human demonstrations via
  contact-anchored retargeting and residual policy learning.
\newblock \emph{arXiv preprint arXiv:2609.24093}, 2026.

\bibitem[Yao et~al.(2026)Yao, Xu, Zhang, Liu, Li, Wei, Chen, Huang, Wan, Ma,
  Zhao, Gao, Tomizuka, Ma, and Ding]{yao2026dexverse}
Yunchao Yao, Zhuxiu Xu, Tianqi Zhang, Zixian Liu, Sikai Li, Zhenyu Wei, Feng
  Chen, Dihong Huang, Kechang Wan, Chenyang Ma, Shuqi Zhao, Shenghua Gao,
  Masayoshi Tomizuka, Yi Ma, and Mingyu Ding.
\newblock {DexVerse}: A modular benchmark for multi-task, multi-embodiment
  dexterous manipulation.
\newblock \emph{arXiv preprint arXiv:2607.08751}, 2026.

\bibitem[Yin et~al.(2025)Yin, Wang, Pineda, Bodduluri, Wu, Abbeel, and
  Mukadam]{yin2025geometric}
Zhao-Heng Yin, Changhao Wang, Luis Pineda, Krishna Bodduluri, Tingfan Wu,
  Pieter Abbeel, and Mustafa Mukadam.
\newblock Geometric retargeting: A principled, ultrafast neural hand
  retargeting algorithm.
\newblock In \emph{2025 IEEE/RSJ International Conference on Intelligent Robots
  and Systems (IROS)}, pages 17376--17382. IEEE, 2025.

\bibitem[Yoo et~al.(2026)Yoo, Zhu, Pezent, Preechayasomboon, Oh, Ichnowski,
  Memar, Abbatematteo, Bharadhwaj, Deshpande, et~al.]{yoo2026softact}
Uksang Yoo, Mengjia Zhu, Evan Pezent, Jom Preechayasomboon, Jean Oh, Jeffrey
  Ichnowski, Amir Memar, Ben Abbatematteo, Homanga Bharadhwaj, Ashish
  Deshpande, et~al.
\newblock Functional force-aware retargeting from virtual human demos to soft
  robot policies.
\newblock \emph{arXiv preprint arXiv:2604.01224}, 2026.

\bibitem[Yuan et~al.(2024)Yuan, Mu, Tao, Fang, Zhang, and
  Su]{yuan2024policydecorator}
Xiu Yuan, Tongzhou Mu, Stone Tao, Yunhao Fang, Mengke Zhang, and Hao Su.
\newblock Policy decorator: Model-agnostic online refinement for large policy
  model, 2024.

\bibitem[Zhan et~al.(2024)Zhan, Yang, Zhao, Mao, Xu, Lin, Li, and
  Lu]{zhan2024oakink2}
Xinyu Zhan, Lixin Yang, Yifei Zhao, Kangrui Mao, Hanlin Xu, Zenan Lin, Kailin
  Li, and Cewu Lu.
\newblock Oakink2: A dataset of bimanual hands-object manipulation in complex
  task completion.
\newblock In \emph{2024 IEEE/CVF Conference on Computer Vision and Pattern
  Recognition (CVPR)}, pages 445--456. IEEE, 2024.

\bibitem[Zhao et~al.(2025)Zhao, Kwon, Streli, Pollefeys, and
  Holz]{zhao2025egopressure}
Yiming Zhao, Taein Kwon, Paul Streli, Marc Pollefeys, and Christian Holz.
\newblock Egopressure: A dataset for hand pressure and pose estimation in
  egocentric vision.
\newblock In \emph{2025 IEEE/CVF Conference on Computer Vision and Pattern
  Recognition (CVPR)}, pages 27727--27738. IEEE, 2025.

\bibitem[Zhu et~al.(2026)Zhu, Liu, Jain, Li, Noori, Lin, Zhao, Welsh, Verghese,
  Liu, Wang, Da, Luo, Kulkarni, Bhatti, Zhu, Fan, Wen, Xu, Pouya, and
  Chang]{zhu2026learning}
Xinghao Zhu, Zixi Liu, Shalin Jain, Chenran Li, Milad Noori, Michael~Andres
  Lin, Huihua Zhao, John Welsh, Mrinal Verghese, Wei Liu, Tingwu Wang, Xingye
  Da, Zhengyi Luo, Vishal Kulkarni, Naema Bhatti, Yuke Zhu, Linxi Fan, Bowen
  Wen, Danfei Xu, Soha Pouya, and Yan Chang.
\newblock Learning dexterous manipulation using contact wrench guidance from
  human demonstration.
\newblock \emph{arXiv preprint arXiv:2607.00033}, 2026.

\end{thebibliography}
